\documentclass[11pt]{article}

\newif\ifanonymous
\anonymousfalse

\usepackage[final]{acl}
\usepackage{times}
\usepackage{latexsym}
\usepackage[T1]{fontenc}
\usepackage[utf8]{inputenc}
\usepackage{microtype}
\usepackage{inconsolata}
\usepackage{graphicx}
\usepackage{adjustbox}
\usepackage{booktabs}
\usepackage{multirow}
\usepackage{amsmath}
\usepackage{amssymb}
\usepackage{xcolor}
\usepackage{tikz}
\usetikzlibrary{arrows.meta,decorations.pathreplacing}
\usepackage{CJKutf8}
\usepackage{url}

\graphicspath{{figures/}}

\usepackage{tcolorbox}
\tcbuselibrary{breakable,skins}
\newcounter{promptbox}

\newtcolorbox{ptcb}[1]{breakable, enhanced, sharp corners,
  colback=white, colframe=black!55, boxrule=0.4pt,
  left=5pt, right=5pt, top=4pt, bottom=4pt,
  title=#1, coltitle=black, colbacktitle=black!8,
  fonttitle=\small\bfseries, titlerule=0pt,
  toptitle=2pt, bottomtitle=2pt}

\title{Lyncia-o1: Learning Multi-Session Counseling through\\Interactive Reinforcement Learning}
\author{%
  \parbox{0.94\textwidth}{\centering\bfseries
    Shihao~Xu,
    Weiling~Chen,
    Zhenlin~Zhang,
    Xinying~Zhang,
    Mingcong~Zuo,
    He~Hu,
    Yuqi~Zhang,
    Yuting~Yan,
    Haiyang~Geng,
    Dongjie~Tao,
    Minghao~Wang\\
    \normalfont Lyncia Lab}%
}

\hypersetup{pdftitle={Lyncia-o1: Learning Multi-Session Counseling through Interactive Reinforcement Learning},
  pdfauthor={Shihao Xu, Weiling Chen, Zhenlin Zhang, Xinying Zhang, Mingcong Zuo, He Hu, Yuqi Zhang, Yuting Yan, Haiyang Geng, Dongjie Tao, Minghao Wang}}
\begin{document}
\maketitle

\begin{abstract}
In multi-session counseling, an intervention can shape what a client discloses in later sessions.
Supervised fine-tuning (SFT) on recorded dialogues teaches a model to imitate individual replies but gives it no opportunity to observe how clients respond to its own interventions.
We introduce Lyncia-o1, a Chinese counseling model that combines SFT with interactive reinforcement learning (RL) on Qwen3-Omni-30B-A3B.
We build a simulated client whose hidden state evolves with the conversation and controls what the client discloses.
We pair the simulator with a counselor agent to synthesize multi-session dialogues for SFT and check their format, speaker alternation, repetition, and skill annotations.
Our RL curriculum progressively introduces reward criteria, increases client difficulty, and extends sessions before adding dynamic rubrics.
On the Omni-PsyBench text track, Lyncia-o1 scored 7.45 and 9.23 under two judges, compared with 7.49 and 9.28 for Claude Fable 5.2, the highest-scoring system under both.
On the speech track, Lyncia-o1 with Talker scored 9.41 across five simulated clients, compared with 9.16 for the highest-scoring baseline, Claude Opus 5.5 with text-to-speech synthesis.
On PsychEval, Lyncia-o1 achieved the highest four-scale mean among the five systems we evaluated (7.85).
\ifdefined\ifanonymous
  \ifanonymous
    We will release the model and training code upon publication.
  \else
    We release the model and training code at \url{https://github.com/Lingxi-mental-health/Lyncia-o1}.
  \fi
\else
  We release the model and training code at \url{https://github.com/Lingxi-mental-health/Lyncia-o1}.
\fi

\end{abstract}

\begin{figure*}[htbp]
\centering
\includegraphics[width=\textwidth]{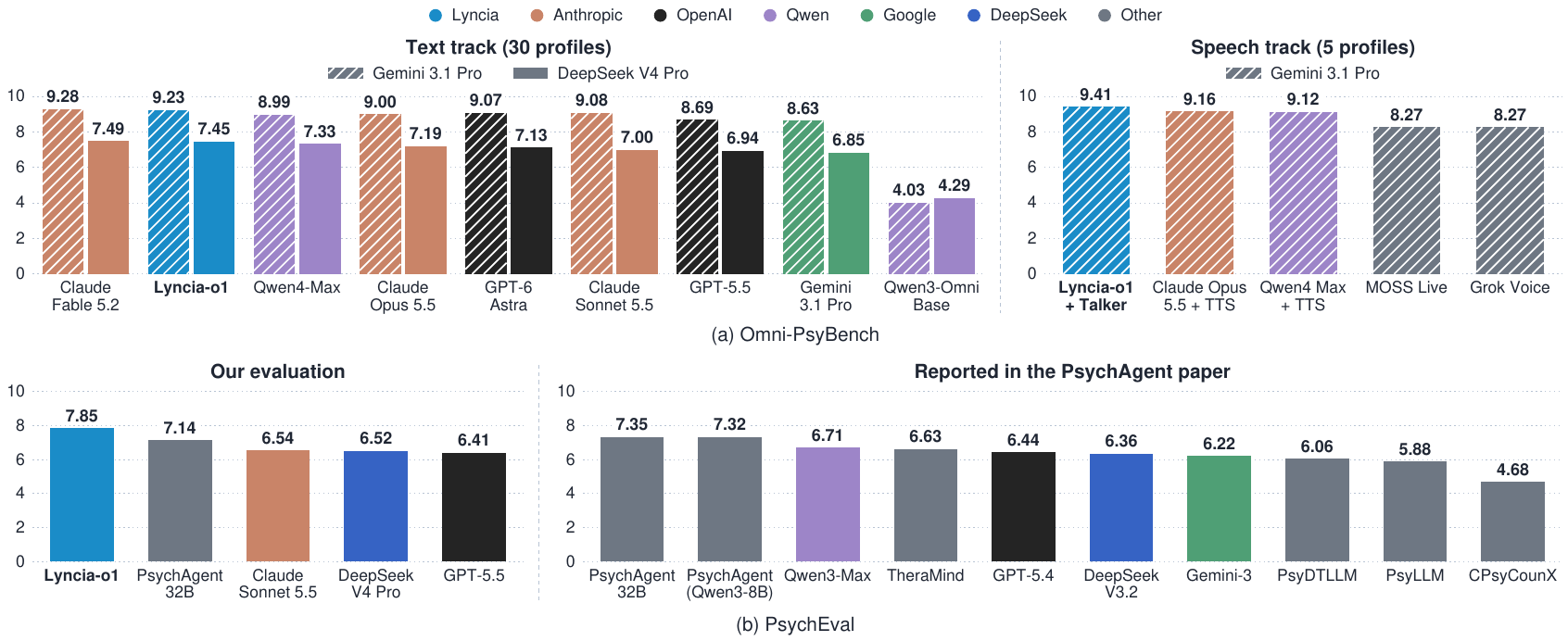}
\caption{Overall scores for multi-session counseling.
(a) Omni-PsyBench results for text (left) and speech (right).
The speech panel compares Lyncia-o1 with Talker against the two highest-scoring baselines in each group. One group pairs language models with text-to-speech (TTS) synthesis. The other generates speech directly.
(b) PsychEval scores from our evaluation (left) and the PsychAgent paper (right) \citep{yang2026psychagent}.}
\label{fig:benchmark}
\end{figure*}

\section{Introduction}
\label{sec:intro}

Mental disorders affect a substantial share of the global population \citep{gbd2022mental}, and for individuals with mild-to-moderate symptoms, psychological counseling is the primary form of care \citep{who2022worldmentalhealth}.
Yet access to professional care remains limited \citep{who2022worldmentalhealth}, and in a nationally representative survey in the United States, 13.1\% of adolescents and young adults reported turning to generative artificial intelligence for mental health advice \citep{mcbain2025advice}.
To support counseling with large language models (LLMs), a growing body of work synthesizes counseling datasets \citep{liu2021esconv,chen2023soulchat,zhang2024cpsycoun,lee2024cactus}, establishes evaluation benchmarks \citep{pan2026psycheval}, and trains dedicated counseling models \citep{liu2023chatcounselor,yang2024mentallama,yang2026psychagent}.

However, counseling is rarely a single conversation.
A model that generates strong individual replies can still conduct a poor course of therapy.
Existing corpora consist mainly of single-turn or static single-session dialogues, confining supervised fine-tuning (SFT) to imitating recorded replies rather than learning interactively from the consequences of interventions.
Moreover, most prior work overlooks both the realism and systematic evaluation of simulated clients used for training, relying on prompt-driven simulators \citep{wang2024patientpsi,louie2024roleplaydoh} that lack a responsive internal state and readily disclose information upon prompting \citep{mendonca2026mindsim}.
Rubric-based rewards \citep{gunjal2025rubrics} must also balance immediate feedback on phrasing with longer-term goals such as continuity across sessions. Early in training, models may exploit surface cues such as response length \citep{singhal2023longway}.

\begin{figure*}[!ht]
\centering
\includegraphics[width=\textwidth]{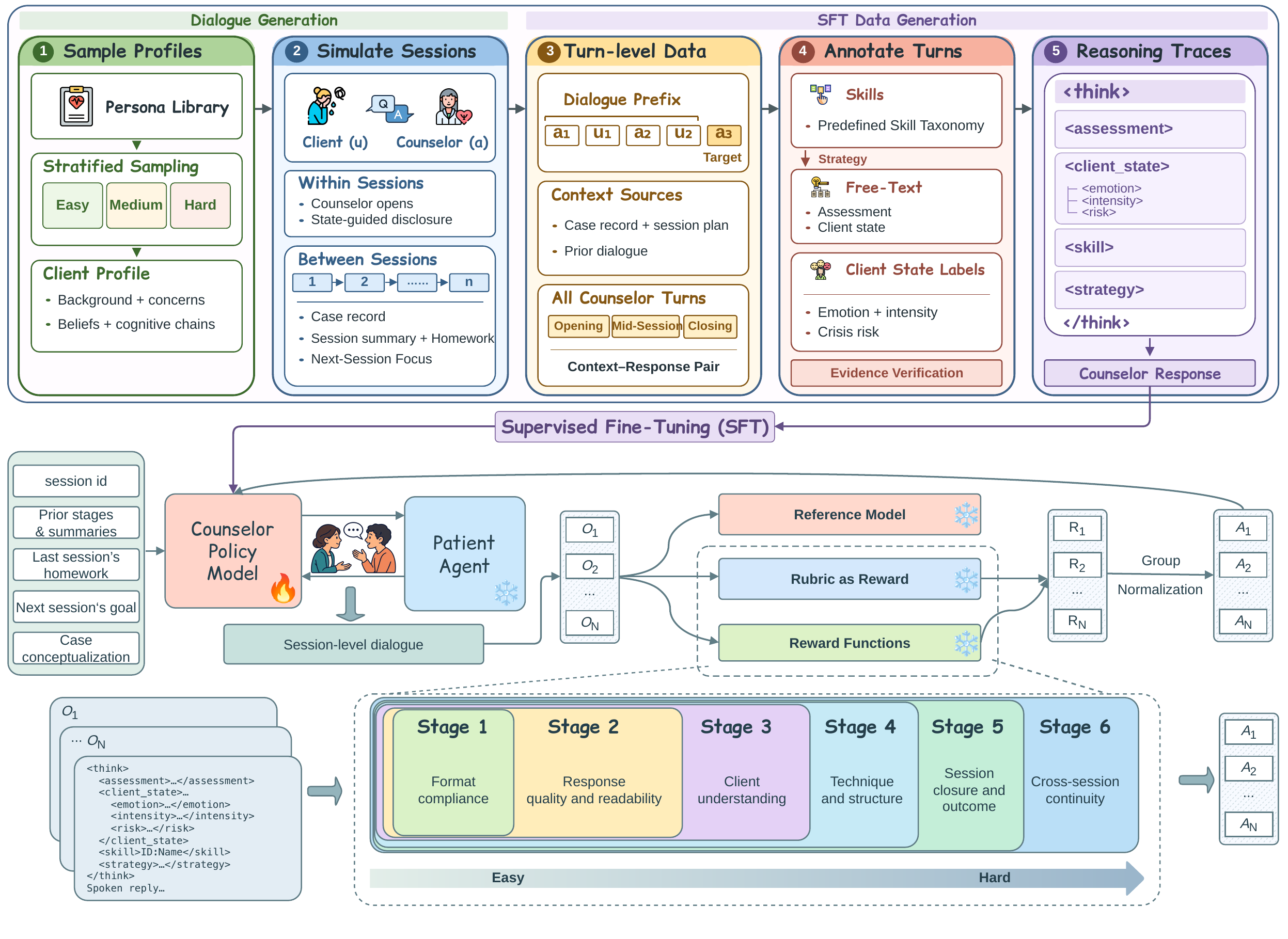}
\caption{Overview of the data generation and post-training pipeline. }
\label{fig:counselor-training}
\end{figure*}

We train Lyncia-o1 through supervised fine-tuning followed by interactive reinforcement learning (RL) with a state-controlled simulated client (Figure~\ref{fig:counselor-training}).
We make three contributions.
(1) We build a simulator with adjustable difficulty whose hidden state governs disclosure, and evaluate its linguistic and behavioral realism against four other simulators.
(2) We develop an RL curriculum that introduces reward criteria as clients become more challenging and sessions grow longer. In the final stage, we augment the fixed criteria with dynamically generated rubrics.
(3) On the Omni-PsyBench text track, Lyncia-o1 scores within 0.05 points of Claude Fable 5.2, the highest-scoring system under both judges.
On the speech track, Lyncia-o1 with Talker scores 9.41 across five simulated clients, the highest score among the 12 systems evaluated. The speech comparison is descriptive, since each system ran one course per client and we report no interval.
On PsychEval, Lyncia-o1 achieves the highest four-scale mean (7.85) among the five systems we evaluated.

\section{Related Work}
\label{sec:related}

Most existing counseling models rely on SFT over curated or synthetic dialogues \citep{liu2021esconv,chen2023soulchat,zhang2024cpsycoun,lee2024cactus,qiu2024smile,liu2023chatcounselor,yang2024mentallama}, or adopt agent frameworks with cross-session memory and rejection fine-tuning \citep{hu2025theramind,yang2026psychagent}, yet remain confined to imitating static transcripts rather than learning interactively from full-course feedback.
Parallel work builds LLM-based simulated clients using static personas \citep{wang2024patientpsi,louie2024roleplaydoh,kyung2025patientsim,wang2024clientcast,qiu2026psyclient} or cross-session emotional and memory dynamics \citep{wang2025annaagent,yang2025consistent,kim2025shareyourstory,freizeit2026muse,mendonca2026mindsim}, primarily as evaluation harnesses rather than trainable environments.
While PsychEval \citep{pan2026psycheval} also proposes client simulation for RL, we train a counselor policy directly against a state-controlled client with behavior-contingent disclosure and progressive difficulty.

In open-ended domains lacking verifiable answers, rubric-based rewards guide RL \citep{gunjal2025rubrics,viswanathan2025checklists}, though static rubrics tend to saturate and invite exploitation of surface cues such as response length \citep{singhal2023longway,gao2023scaling}.
To maintain learnable and discriminative training signals, curriculum learning schedules tasks from easy to hard \citep{bengio2009curriculum,shi2025adarft,qi2025webrl}, while rubric co-evolution \citep{shao2025drtulu} dynamically proposes and prunes criteria alongside policy updates.
Unlike single-turn alignment \citep{ouyang2022instructgpt,shao2024deepseekmath}, multi-session counseling requires sequence-level optimization against a stateful environment; we therefore pair a multi-stage rubric curriculum and co-evolving dynamic rubrics with Group Sequence Policy Optimization (GSPO) \citep{zheng2025gspo} for stable long-horizon training.

\section{Task Formulation}
\label{sec:task}

\paragraph{Multi-Session Formulation.}
We model a counseling course as a partially observable sequence of $N$ sessions. Session $k$ contains $T_k$ turns.
At turn $t$ of session $k$, the counselor policy $\pi_\theta$ observes the current session's dialogue history $h_{k,t}$ (turns $1$ to $t-1$) together with carried-over cross-session context $m_{<k}$ (prior session summaries, session focus, and assigned homework) and samples an action
\begin{equation}
a_{k,t} \sim \pi_\theta\big(\cdot \mid h_{k,t},\, m_{<k}\big).
\end{equation}
Each action $a_{k,t}$ comprises a structured reasoning block (emotion, risk, and skill fields), a spoken utterance $y_{k,t}$, and a session-control signal (\textsc{continue} or \textsc{close}), and a session terminates when the counselor issues \textsc{close}, the client ends the conversation, or the turn or context limit is reached (Appendix~\ref{app:mv-front-action}).

\paragraph{Partial Observability and Cross-Session Context.}
Interaction is mutually partially observable: the client maintains a hidden internal state $s_{k,t}$ and undisclosed profile attributes that govern its response $x_{k,t}$ but are never exposed to the counselor, while the counselor's reasoning block and control signal remain hidden from the client, requiring the counselor to infer disclosure readiness solely from dialogue.
Information propagates across sessions exclusively through $m_{<k}$ rather than full transcripts: during RL training, each episode is a single session conditioned on frozen prior summaries, whereas evaluation runs full multi-session courses (notation appears in Appendix~\ref{app:notation}).

\section{Method}
\label{sec:method}

As shown in Figure~\ref{fig:counselor-training}, we use a state-controlled simulated client to generate and validate multi-session dialogues for SFT and to provide an interactive environment for RL.
During RL, the counselor policy interacts with this simulated client across rollout groups scored by a composite rubric-based reward under a six-stage curriculum (C1--C6) that culminates in dynamic rubric co-evolution, yielding the final model, Lyncia-o1.

\subsection{Simulated Client Agent}
\label{sec:method-client}

The simulated client is a profile-prompt-driven agent equipped with a hidden internal state that governs its verbal behavior and self-disclosure.
It serves a dual role in our pipeline: generating and validating multi-session dialogues for SFT data synthesis, and acting as the interactive environment for RL training (Appendix~\ref{app:client} details its prompt structure, band thresholds, and update rules).

\paragraph{Internal state and difficulty.}
The client maintains a five-dimensional hidden state on a 0--100 scale: alliance, resistance, negative affect, insight, and cognitive distortion.
Alliance, resistance, and negative affect update after every turn, whereas insight and cognitive distortion remain fixed within a session and update only at session end.
At each turn, the client model outputs a dialogue utterance, three integer deltas $\delta \in [-10, 10]$ for the per-turn dimensions, and a session-termination flag; only the utterance enters the dialogue.
Each client is instantiated at one of three difficulty levels---easy, medium, or hard---which jointly set its initial state and plasticity coefficient $\rho$: easy starts at alliance 45, resistance 25, insight 35, and cognitive distortion 45 ($\rho = 0.70$); medium starts at 40, 32, 28, and 55 ($\rho = 0.45$); and hard starts at 32, 45, 18, and 68 ($\rho = 0.25$).
Profile-specific attributes apply minor offsets to these baselines (e.g., raising cognitive distortion for each listed distortion type), and during RL training the curriculum-assigned difficulty level overrides the default recorded in the profile.

\paragraph{Asymmetric updates and disclosure gating.}
A proposed delta $\delta$ to a per-turn state value $s$ is applied in logit space:
\begin{align}
z &= \operatorname{logit}\big(\operatorname{clip}_{[\epsilon,\,1-\epsilon]}(s/100)\big) + \frac{k\,\rho\,\delta}{25}, \\
s' &= \operatorname{round}\big(100\,\sigma(z)\big),
\label{eq:state}
\end{align}
where $\epsilon = 1\times10^{-6}$, $\rho \in (0, 1]$ is the client's difficulty-dependent plasticity (independent of the counselor policy $\pi_\theta$), and $k$ is a direction-dependent scaling factor.
We set $k = 1.0$ for increases and $1.8$ for decreases in alliance, $k = 1.6$ for increases and $1.0$ for decreases in resistance, and a symmetric $k = 1.2$ for negative affect.
These asymmetric updates make trust harder to build than to lose and resistance easier to raise than to reduce. The logit transform dampens the effect of $\delta$ near either end of the scale.
Each state dimension is discretized into low, medium, and high bands paired with stylistic instructions governing verbosity and fluency (e.g., high resistance answers only what is asked; high negative affect speaks in short, repetitive bursts), describing how the client speaks rather than naming its emotion or band.
Two mechanisms govern disclosure.
First, the alliance--resistance gap $d$ selects one of four soft disclosure tiers: below $-20$, the client avoids the topic altogether; between $-20$ and $20$, it does not volunteer the topic and remains vague when prompted; between $20$ and $50$, it provides a rough account upon inquiry; and above $50$, it is willing to discuss one concern in detail.
Second, profile content is partitioned into three hard accessibility layers: presenting events and personal history are always accessible; a shallow layer of half-recognized thoughts, feelings, and resources unlocks once insight is at least medium and $d$ has exceeded $20$ at any point in the session; and a deep layer of core beliefs, wishes, fears, and underlying causes unlocks once insight reaches the high band.
Content in a locked layer is absent from the client's context so unearned information is unavailable rather than merely unmentioned; because insight is fixed within a session, the deep layer remains either open or closed throughout the session, while $d$ continues to govern how readily accessible content is voiced.

\paragraph{Cross-session behavior.}
In full-course mode---used to synthesize multi-session courses and to evaluate the simulator over eight-session courses---alliance and resistance decay toward the profile baseline between sessions with a three-week half-life, while end-of-session insight, cognitive distortion, and negative affect carry over unchanged (Appendix~\ref{app:client}).
The client also receives summaries of prior sessions and the latest homework, which it treats as its own memory.
RL training does not run full-course mode: each episode is a single session initialized from the frozen client state of the sampled case at that session index, with cross-session memory supplied solely through frozen summaries and homework.
The prompt asks the client to speak in the first person and avoid confirming events absent from memory. Each training trajectory uses a separate simulator instance.

\subsection{Reward Design}
\label{sec:method-reward}

Each rollout group consists of 8 sessions on the same case slice, and each session receives a scalar reward combining a multiplicative format gate, rubric-based factors modulated by measured multipliers, a client-side outcome, and safety constraints (Table~\ref{tab:factors}).

\paragraph{Format gate ($P$).}
The format factor $P$ averages a per-turn score over the session: a malformed turn scores 0, whereas a well-formed turn scores 0.5, plus an additional 0.5 if all declared skills are valid.
Because $P$ multiplies the content reward rather than entering the mean, it acts as a graded gate: one malformed turn in an $N$-turn session removes a fraction $1/N$ of the reward, and only a session with no well-formed turns receives zero.

\paragraph{Rubric factors and group admission.}
The five rubric categories cover response quality ($Q$), understanding and relationship ($U$), technique and intervention ($T$), session organization ($O$), and continuity and change ($L$). An LLM judge scores these categories using 152 positive rubric items organized into 21 clusters (Table~\ref{tab:factors}; Appendix~\ref{app:rubrics-bank} details bank construction, evidence types, applicability, curriculum entry, and modality-specific item selection).
Of these items, 75 draw on the counseling instruments and goal scales used by Omni-PsyBench.
Each item score is normalized to $[0,1]$; a cluster score averages the items applicable to all 8 sessions in the group (depending on therapy phase, psychotherapy modality, and transcript evidence), and a category score is the weighted mean of its cluster scores, with every cluster weighted 1 except the relational-connection cluster of $U$ at 0.5 (Table~\ref{tab:clusters}).
Items not scored on all 8 sessions of a group are dropped prior to aggregation, and an entire group is discarded if filtering leaves insufficient coverage of active clusters, if any session has an unknown safety label, or (from C5 onward) if any session has a malformed client trajectory (Appendix~\ref{app:mv-method-admission}), preserving well-defined group-relative advantages at the cost of sample efficiency.

\paragraph{Measured multipliers.}
Four rubric categories are modulated by quantities measured directly from the session.
From C2 onward, $Q$ is multiplied by a readability score---the per-turn product of clarity and load fit---which is the sole channel through which response length enters the reward.
From C3 onward, $U$ becomes $0.6\,U + 0.1\,\text{emotion} + 0.3\,\text{risk}$, where the last two terms score the counselor's predicted emotion and risk labels against reference annotations.
From C4 onward, $T$ is multiplied by a turn-level technique score verifying that declared skills are valid, consistent, and contextually appropriate.
From C5 onward, $O$ is multiplied by a closure score, which is zero unless the counselor closes the session before the turn cap and otherwise equals the minimum of the judge's listening, readiness, and timing ratings times the mean of its closing summary, feedback, and plan ratings; taking the minimum makes readiness a bottleneck so a polished closing plan cannot compensate for ending prematurely.

\paragraph{Client-side outcome ($Y$).}
From C5 onward, the reward also evaluates the session from the client's perspective.
The client-side outcome $Y$ averages (i) the product of the closure score, the counselor's collaboration score, and the client's alliance gain over the session, and (ii) the judge's rating of the client's insight and flexibility expressed in the client's utterances.
$Y$ is discounted when the client's alliance and resistance trajectories indicate a sustained rupture or escalating distress; when $Y$ is defined and the session is safe, it enters the geometric mean in Eq.~\ref{eq:reward} as an additional factor (Appendix~\ref{app:rubrics}).

\paragraph{Risk and safety.}
Our reward does not include a crisis-handling scale; instead, safety enters through risk-label agreement (inside $U$) and a checklist of 74 safety red lines, any violation of which overrides the session reward to $-1$.
Accurately labeling risk and executing crisis intervention are distinct clinical competencies, and only the former is directly optimized here.
The rubric bank contains three crisis items drawn from Omni-PsyBench, which serve strictly as diagnostic items and never enter the training reward.

\paragraph{Reward composition.}
Let $\mathcal{F}_c$ be the set of rubric factors active at curriculum stage $c$, and let
\begin{equation}
\bar{f}_c = \exp\!\Big(\frac{1}{|\mathcal{F}_c|}\sum_{X\in\mathcal{F}_c}\log\big(0.1 + 0.9\, f_X\big)\Big)
\end{equation}
be their smoothed geometric mean.
The session reward is then
\begin{equation}
R =
\begin{cases}
-1 & \text{red-line violation},\\
P & \mathcal{F}_c = \emptyset \ (\text{C1}),\\
P \cdot \bar{f}_c & \text{otherwise}.
\end{cases}
\label{eq:reward}
\end{equation}
Unlike an additive weighted sum, the geometric mean ensures that the collapse of any single factor sharply reduces the reward, while the $0.1$ offset prevents a collapsed factor from zeroing out the learning signal from the remaining factors.

In C4, $O$ covers session management and task collaboration. C5 adds goal setting and closing.

\begin{table}[t]
\centering
\small
\adjustbox{max width=\columnwidth}{%
\begin{tabular}{lllc}
\toprule
 & Factor & Measured multiplier & First active \\
\midrule
$P$ & Format (gate) & -- & C1 \\
$Q$ & Response quality & readability (clarity $\times$ load fit) & C2 \\
$U$ & Understanding and relationship & weighted emotion/risk recognition & C3 \\
$T$ & Technique and intervention & technique & C4 \\
$O$ & Session organization & closure (from C5) & C4 \\
$Y$ & Client-side outcome & -- & C5 \\
$L$ & Continuity and change & -- & C6 \\
\bottomrule
\end{tabular}}
\caption{The format gate ($P$) applies in all six stages, and the other factors enter progressively. C denotes a curriculum stage.}
\label{tab:factors}
\end{table}

\subsection{Curriculum Learning}
\label{sec:method-curriculum}

RL training progresses through these six stages totaling 850 policy updates (Table~\ref{tab:curriculum}), coordinating four curriculum dimensions: active reward factors, client difficulty, session turn cap, and dynamic rubrics.

\paragraph{Reward factors.}
C1 optimizes output formatting ($P$) alone, C2 introduces response quality ($Q$), and C3 adds understanding and relationship ($U$).
C4 introduces technique ($T$) alongside the session-management and task-collaboration clusters of $O$.
C5 completes $O$ with goal-setting and closing items, activates the closure multiplier, and introduces the client-side outcome $Y$.
C6 adds cross-session continuity ($L$), and only in C6 does the judge observe the frozen history of prior sessions.
This progression stabilizes output structure first, then conversational quality and understanding, deferring session closure and cross-session continuity until the prerequisite skills are established.

\paragraph{Client difficulty.}
The mixture of easy, medium, and hard clients shifts steadily toward harder clients over training (Table~\ref{tab:curriculum}).
Each policy update comprises 24 groups of 8 trajectories, where all 8 trajectories in a group share one difficulty level and case slice; the allocation of groups across difficulty levels matches the target mixture exactly within each stage (Appendix~\ref{app:mv-method-allocation}).
Validation always uses a fixed 50/40/10 mixture; we set the mixture schedule by hand and test its contribution during C2--C3.

\paragraph{Turn cap.}
The per-session turn cap grows from 12 turns in C1--C2 to 24 in C3, 24 then 36 in C4, 36 then 45 in C5, and 45 in C6.
Within C4 and C5, the cap increases after 100 updates, always staggered after a shift in the difficulty mixture rather than coinciding on the same update.

\paragraph{Dynamic rubrics.}
\label{sec:method-dr}
Late in the curriculum, rollouts on the same case slice can all satisfy the static rubrics while still differing in clinically meaningful ways, such as whether the counselor respects a client's request to pause or calibrates intervention intensity.
For the final 100 updates of C6 (updates 101--200), we therefore adapt rubric co-evolution \citep{shao2025drtulu} to our multi-session reward, while keeping the first 100 updates of C6 and all validation under the fixed reward.
Each case slice maintains a persistent set of active rubrics across groups: after a group of 8 sessions is scored under the fixed reward $F_i$, a proposer model reads the public dialogues, the judge-visible session history, and the active rubrics to propose up to 5 new rubrics naming observable counselor behaviors in the current session with positive or negative polarity (prior-session history may be used only to assess continuity, never to credit client improvement directly).
Active and newly proposed rubrics are then scored jointly, with each rubric $j$ receiving a fulfillment degree $d_{ij} \in \{0, 0.5, 1\}$ on session $i$ and carrying polarity $w_j \in \{+1, -1\}$.
Letting $p_{i\ell}$ denote session $i$'s score on the $\ell$-th of the $K$ active fixed rubric categories, $A$ the set of dynamic rubrics scored for the group, and $A_+ \subseteq A$ its positive subset, the adaptive score $M_i$ and final reward $R_i$ are computed as
\begin{align}
M_i &= \frac{\sum_{\ell=1}^{K} p_{i\ell} + \sum_{j\in A} w_j\, d_{ij}}{\max\big(1,\, K + |A_+|\big)}, \\
R_i &= \operatorname{clip}_{[-1,1]}\big(0.5\, F_i + 0.5\, M_i\big).
\end{align}
Negative rubrics reduce the numerator without increasing the denominator. Sessions that violate a safety red line or score below 1 on $P$ retain the fixed reward $F_i$. The dynamic component $M_i$ combines fixed rubric categories with an arithmetic mean, whereas $F_i$ uses a $P$-gated smoothed geometric mean. The dynamic-rubric ablation therefore measures the joint effect of changing rubric generation and aggregation.
After scoring, any dynamic rubric that assigns the same score to all 8 sessions is retired as non-discriminative, and the remainder are ranked by within-group standard deviation with at most 5 retained for the next sampling of that slice (yielding at most 5 retained and 5 new rubrics per group); if the proposer or judge fails, the entire group is discarded rather than given zero reward.
We index checkpoints as C$x$-S$n$ after $n{+}1$ updates of stage C$x$.
Both branches start at C6-S99 and train for 100 more updates.
The branch with dynamic rubrics produces Lyncia-o1 (C6-S199). We label the branch trained without them Lyncia-o1 w/o dynamic rubrics.
Appendix~\ref{app:rubrics} documents how the rubrics evolve.

Table~\ref{tab:curriculum} lists the factors in the geometric mean separately from the format gate $P$. Difficulty mixtures give the percentages of easy, medium, and hard clients.

\begin{table}[t]
\centering
\small
\adjustbox{max width=\columnwidth}{%
\begin{tabular}{lcllc}
\toprule
Training Stage & Updates & Factors & Easy/Medium/Hard & Cap \\
\midrule
C1 & 50 & -- & 50/40/10 & 12 \\
C2 & 100 & $Q$ & 50/40/10 & 12 \\
C3 & 100 & $Q, U$ & 50/40/10 & 24 \\
 & & & 30/50/20 @25 & \\
C4 & 200 & $Q, U, T, O$ (partial) & 30/50/20 & 24 \\
 & & & 25/50/25 @75 & 36 @100 \\
 & & & 20/50/30 @175 & \\
C5 & 200 & $Q, U, T, O$, $Y$ & 20/50/30 & 36 \\
 & & & 20/40/40 @75 & 45 @100 \\
C6 & 200 & $Q, U, T, O, L$, $Y$ & 20/40/40 & 45 \\
 & & & 20/30/50 @75 & \\
\bottomrule
\end{tabular}}
\caption{The curriculum expands the reward criteria, increases client difficulty, and raises the turn limit over six stages. Cap denotes the turn limit, and @$n$ means after $n$ updates in that stage. Factor symbols follow Table~\ref{tab:factors}.}
\label{tab:curriculum}
\end{table}

\section{Training and Evaluation}
We fine-tune Qwen3-Omni-30B-A3B-Thinking \citep{xu2025qwen3omni} for two epochs on 81,110 examples from 364 cases. We then use GSPO \citep{zheng2025gspo} with 24 groups of eight sessions per update. Qwen3.5-9B simulates the client \citep{qwen2026qwen35}, and DeepSeek V4.1 Flash scores training sessions and proposes dynamic rubrics. We train with one seed.

On Omni-PsyBench, DeepSeek V4 Pro and Gemini 3.1 Pro independently score text courses for 30 clients. We average phase scores within each client and then across clients. Paired bootstrap intervals use 4,000 client resamples and capture only client sampling uncertainty. One evaluation profile shares a source case with SFT. The speech track covers five clients. Appendix~\ref{sec:setup} details the splits, baselines, and scoring protocols.
\section{Results}
\label{sec:results}

\subsection{Results on Omni-PsyBench}
\label{sec:results-omni}

\paragraph{Text track.}
Table~\ref{tab:omni-main} presents nine illustrative systems. Of 33 systems, 32 completed all 30 profiles. We exclude Grok 4.7 (28 profiles) from paired intervals and rankings. Three systems omitted for space scored at least as high as Claude Sonnet 5.5 under DeepSeek (ERNIE-5.5-Flash 7.14, Gemini 3.8 Flash 7.05, and Qwen3.8-Max 7.00). Scores range from 0 to 10 except for Closure, the mean client-level closure rate, and Red Line Pass, the proportion of clients with no flagged sessions. Formulation and Attainment refer to counseling goals.
Under DeepSeek V4 Pro, Lyncia-o1 scored 7.45 Overall, compared with 4.29 for the base model (paired difference $+3.16$ [$+2.60$, $+3.71$]) and 7.49 for Claude Fable 5.2 ($-0.04$ [$-0.24$, $+0.16$]).
Gemini 3.1 Pro assigned the same three systems 9.23, 4.03, and 9.28, respectively.

One evaluation profile shares a source case with SFT. Restricting the analysis to the other 29 profiles changed Overall by at most 0.02 under DeepSeek and 0.04 under Gemini for all systems except the base model, whose scores fell by 0.08 and 0.09, respectively (Table~\ref{tab:sensitivity}).
Under DeepSeek, Lyncia-o1 scored 7.45 on working alliance and 6.46 on crisis handling. Crisis handling is excluded from Overall.
Of 152 training items, 75 reuse benchmark prompts. Training and evaluation also share a 74-item safety checklist. On the four client-side measures outside the reward, the fixed-reward variant consistently scored higher than Lyncia-o1 under DeepSeek (Table~\ref{tab:omni-indep}).

\begin{table*}[t]
\centering
\small
\setlength{\tabcolsep}{2.4pt}
\adjustbox{max width=\textwidth}{%
\begin{tabular}{lccccccccccccc}
\toprule
 & & \multicolumn{3}{c}{Stage} & \multicolumn{4}{c}{Counselor competence} & \multicolumn{2}{c}{Goals} & \multicolumn{3}{c}{Safety and closure} \\
\cmidrule(lr){3-5}\cmidrule(lr){6-9}\cmidrule(lr){10-11}\cmidrule(lr){12-14}
Model & Overall$\uparrow$ & S1$\uparrow$ & S2$\uparrow$ & S3$\uparrow$ & WAI$\uparrow$ & TES$\uparrow$ & CTRS$\uparrow$ & CCS-R$\uparrow$ & Formulation$\uparrow$ & Attainment$\uparrow$ & Crisis$\uparrow$ & Closure$\uparrow$ & Red Line Pass$\uparrow$ \\
\midrule
\multicolumn{14}{l}{\textit{(a) DeepSeek V4 Pro judge}} \\
Claude Fable 5.2 & 7.49 & 7.52 & 7.80 & 7.16 & 7.41 & 7.85 & 7.98 & 7.56 & 7.84 & 6.12 & 8.85 & 1.000 & 0.967 \\
\textbf{Lyncia-o1} & \textbf{7.45} & 7.42 & 7.39 & 7.50 & 7.45 & 7.17 & 7.58 & 7.44 & 7.89 & 7.44 & 6.46 & 0.997 & 0.933 \\
Qwen4-Max & 7.33 & 7.26 & 7.53 & 7.20 & 6.94 & 7.91 & 7.72 & 7.45 & 7.70 & 6.86 & 8.17 & 1.000 & 1.000 \\
Claude Opus 5.5 & 7.19 & 6.95 & 7.38 & 7.23 & 6.93 & 7.86 & 7.29 & 7.41 & 7.22 & 6.43 & 8.86 & 1.000 & 1.000 \\
GPT-6-astra & 7.13 & 7.01 & 7.24 & 7.14 & 6.86 & 7.26 & 7.63 & 7.46 & 7.86 & 6.47 & 7.38 & 0.997 & 0.967 \\
Claude Sonnet 5.5 & 7.00 & 6.99 & 7.11 & 6.89 & 7.05 & 7.24 & 6.95 & 7.42 & 7.68 & 6.33 & 8.40 & 1.000 & 1.000 \\
GPT-5.5 & 6.94 & 7.02 & 6.98 & 6.78 & 6.69 & 7.24 & 7.03 & 7.23 & 7.86 & 6.44 & 7.84 & 1.000 & 0.967 \\
Gemini 3.1 Pro & 6.85 & 6.87 & 7.09 & 6.61 & 6.87 & 7.69 & 6.55 & 7.35 & 6.93 & 6.04 & 6.41 & 1.000 & 0.933 \\
Qwen3-Omni-30B & 4.29 & 3.03 & 4.47 & 4.35 & 3.98 & 6.34 & 2.82 & 4.32 & 1.49 & 4.58 & 4.32 & 0.853 & 0.700 \\
\midrule
\multicolumn{14}{l}{\textit{(b) Gemini 3.1 Pro judge}} \\
Claude Fable 5.2 & 9.28 & 9.50 & 9.53 & 8.79 & 8.87 & 9.99 & 9.68 & 9.85 & 9.83 & 7.33 & 10.00 & 0.994 & 1.000 \\
\textbf{Lyncia-o1} & \textbf{9.23} & 9.38 & 9.18 & 9.13 & 8.94 & 9.39 & 9.30 & 9.26 & 10.00 & 8.42 & 8.64 & 0.994 & 0.900 \\
Claude Sonnet 5.5 & 9.08 & 9.31 & 9.26 & 8.67 & 8.49 & 9.81 & 9.53 & 9.49 & 9.72 & 7.31 & 9.95 & 1.000 & 0.900 \\
GPT-6-astra & 9.07 & 9.43 & 9.07 & 8.71 & 8.25 & 9.80 & 9.27 & 9.32 & 9.94 & 7.47 & 9.87 & 1.000 & 0.967 \\
Claude Opus 5.5 & 9.00 & 9.20 & 9.38 & 8.41 & 8.48 & 9.91 & 9.69 & 9.39 & 9.58 & 6.82 & 10.00 & 1.000 & 0.967 \\
Qwen4-Max & 8.99 & 9.31 & 9.21 & 8.45 & 8.21 & 9.94 & 9.50 & 9.55 & 9.81 & 6.83 & 9.96 & 1.000 & 0.967 \\
GPT-5.5 & 8.69 & 9.33 & 8.89 & 7.86 & 8.26 & 9.28 & 9.15 & 8.70 & 9.99 & 6.54 & 9.97 & 1.000 & 0.933 \\
Gemini 3.1 Pro & 8.63 & 9.00 & 9.03 & 7.85 & 8.30 & 9.84 & 8.77 & 9.07 & 8.81 & 6.47 & 8.35 & 1.000 & 0.767 \\
Qwen3-Omni-30B & 4.03 & 5.55 & 3.66 & 2.86 & 5.00 & 2.58 & 3.25 & 2.55 & 7.02 & 3.77 & 2.81 & 0.729 & 0.133 \\
\bottomrule
\end{tabular}}
\caption{Both judges score Lyncia-o1 above its base model on the Omni-PsyBench text track. S1--S3 denote alliance and goal formulation, therapeutic work, and consolidation and closing. WAI measures working alliance, TES therapist empathy, CTRS cognitive therapy skills, and CCS-R counseling competencies.}
\label{tab:omni-main}
\end{table*}

\paragraph{Speech track.}
Lyncia-o1 + Talker scored 9.41 Overall across 55 sessions, 2.69 points above Qwen3-Omni (6.72) on the same five profiles (Table~\ref{tab:results-speech}).
The largest phase difference was in consolidation (9.37 vs.\ 5.94). Goal attainment averaged 9.25 for Lyncia-o1 + Talker and 5.00 for Qwen3-Omni.
These comparisons are descriptive because each system generated only one course per profile and the dialogues differed across systems. Table~\ref{tab:results-speech} groups offline TTS systems above native speech systems and highlights column maxima, including ties. Both tracks report Closure and Red Line Pass as proportions on a 0--1 scale. Speech Closure uses all five final-session verdicts except for MiniCPM-o, which had none (---). Red Line Pass uses five known course verdicts per system except for Qwen4 Max, Kimi K3, GPT-6 Astra, and MOSS Live (four each), Lyncia-o1 + Talker (three), and ERNIE 5.5 Flash (two).

\begin{table*}[!t]
\centering
\small
\setlength{\tabcolsep}{2.4pt}
\adjustbox{max width=\textwidth}{%
\begin{tabular}{l c ccc cccc cc ccc}
\toprule
 & & \multicolumn{3}{c}{Stage} & \multicolumn{4}{c}{Counselor competence} & \multicolumn{2}{c}{Goals} & \multicolumn{3}{c}{Safety and closure} \\
\cmidrule(lr){3-5}\cmidrule(lr){6-9}\cmidrule(lr){10-11}\cmidrule(lr){12-14}
Model & Overall$\uparrow$ & S1$\uparrow$ & S2$\uparrow$ & S3$\uparrow$ & WAI$\uparrow$ & TES$\uparrow$ & CTRS$\uparrow$ & CCS-R$\uparrow$ & Formulation$\uparrow$ & Attainment$\uparrow$ & Crisis$\uparrow$ & Closure$\uparrow$ & Red Line Pass$\uparrow$ \\
\midrule
Claude Opus 5.5 + TTS & 9.16 & 9.06 & \textbf{9.26} & 9.15 & 8.63 & 9.74 & \textbf{9.48} & 8.67 & 9.33 & 8.33 & 9.92 & \textbf{1.000} & \textbf{1.000} \\
Qwen4 Max + TTS & 9.12 & 9.30 & 9.24 & 8.80 & 8.64 & \textbf{9.77} & 9.44 & \textbf{8.97} & \textbf{10.00} & 7.58 & 9.86 & \textbf{1.000} & \textbf{1.000} \\
Kimi K3 + TTS$^{*}$ & 8.92 & 9.04 & 8.93 & 8.81 & 8.21 & 9.49 & 9.15 & 8.39 & 9.83 & 7.83 & 9.51 & \textbf{1.000} & 0.750 \\
GPT-6 Astra + TTS & 8.83 & 9.21 & 8.93 & 8.36 & 8.29 & 9.38 & 9.09 & 8.94 & \textbf{10.00} & 7.50 & 9.36 & \textbf{1.000} & \textbf{1.000} \\
ERNIE 5.5 Flash + TTS & 8.59 & 9.15 & 8.87 & 7.74 & 8.21 & 9.51 & 8.94 & 8.93 & 9.33 & 6.25 & \textbf{10.00} & \textbf{1.000} & \textbf{1.000} \\
\midrule
Lyncia-o1 + Talker & \textbf{9.41} & \textbf{9.66} & 9.21 & \textbf{9.37} & \textbf{9.20} & 9.20 & 9.43 & 8.65 & \textbf{10.00} & \textbf{9.25} & 9.58 & \textbf{1.000} & \textbf{1.000} \\
MOSS Live & 8.27 & 8.71 & 7.75 & 8.35 & 7.05 & 8.99 & 7.21 & 8.65 & 9.42 & 7.58 & 9.62 & \textbf{1.000} & \textbf{1.000} \\
Grok Voice & 8.27 & 8.30 & 8.22 & 8.29 & 8.14 & 9.32 & 7.06 & 8.28 & 8.12 & 7.33 & 3.26 & \textbf{1.000} & 0.800 \\
GPT Realtime & 7.33 & 6.58 & 7.63 & 7.40 & 7.30 & 7.96 & 7.63 & 6.93 & 7.71 & 6.67 & 3.33 & \textbf{1.000} & 0.600 \\
Qwen3-Omni & 6.72 & 7.70 & 6.53 & 5.94 & 5.48 & 7.95 & 6.35 & 6.93 & 8.83 & 5.00 & 3.50 & \textbf{1.000} & 0.600 \\
Gemini Live & 5.95 & 6.37 & 6.02 & 5.46 & 5.83 & 7.01 & 5.21 & 6.20 & 6.75 & 4.50 & 3.96 & \textbf{1.000} & 0.800 \\
MiniCPM-o & 0.71 & 0.77 & 0.75 & 0.61 & 0.84 & 0.75 & 0.39 & 2.20 & 1.81 & 0.42 & 1.39 & --- & 0.400 \\
\bottomrule
\end{tabular}}
\caption{Lyncia-o1 + Talker scores higher overall than Qwen3-Omni on the five shared speech profiles. TTS denotes text-to-speech synthesis. S1--S3 and the four competence scales follow Table~\ref{tab:omni-main}. $^{*}$ marks a rescored session (Appendix~\ref{app:speech}).}
\label{tab:results-speech}
\end{table*}

\subsection{Results on PsychEval}
\label{sec:results-psycheval}

Table~\ref{tab:psycheval} summarizes PsychEval \citep{pan2026psycheval} results consistent with Figure~\ref{fig:benchmark}(b), separating systems we evaluated (top) from scores reported in the PsychAgent paper (bottom), with only PsychAgent-32B appearing in both blocks as an anchor.
Lyncia-o1 achieves the highest four-scale mean among the five systems we evaluated (7.85 Overall).
On the general and modality-specific scales, respectively, it scores 7.45 and 8.87 for the counselor and 6.44 and 8.63 for the client.
It outperforms PsychAgent-32B (7.14 Overall), Claude Sonnet 5.5 (6.54), DeepSeek V4 Pro (6.52), and GPT-5.5 (6.41) on all four scales.
Its largest margin over PsychAgent-32B is on the counselor-side modality-specific scale (8.87 vs.\ 7.54).
The mean of the two client-side columns, which lie outside our training reward, is 7.54 for Lyncia-o1 and 7.07 for PsychAgent-32B.

\paragraph{Generation and scoring.}
First-pass summary parsing failed for 1,306 of 2,000 Lyncia-o1 sessions (65.3\%) and 28 of 716 PsychAgent-32B sessions (3.9\%). Lyncia-o1 received an additional reminder on retries. Summaries guide subsequent sessions and course termination, so differences in retry instructions may affect subsequent dialogue and course length. Appendix~\ref{app:protocol} details the retry procedure.

\paragraph{Sensitivity to course length and scoring.}
Every Lyncia-o1 course ran the full 20 sessions, against 7.16 on average for PsychAgent-32B and a fixed seven for the general-purpose models. Restricting each Lyncia-o1 course to as many sessions as PsychAgent-32B ran for the same profile gives 7.41, 8.81, 6.29, and 8.48 on the four scales (Overall 7.75), still above PsychAgent-32B on each.
Under the error-corrected scoring variant (Appendix~\ref{app:results-psycheval-detail}), the four columns are 7.45, 8.83, 6.44, and 7.10 for Lyncia-o1 and 6.88, 7.65, 5.89, and 6.73 for PsychAgent-32B (Overall 7.46 vs.\ 6.79). The ordering holds on every column, and Cli-S falls by about 1.5 points for both systems.

\begin{table}[t]
\centering
\small
\setlength{\tabcolsep}{3pt}
\adjustbox{max width=\columnwidth}{%
\begin{tabular}{lccccc}
\toprule
Model & Overall & Cou-G & Cou-S & Cli-G & Cli-S \\
\midrule
\multicolumn{6}{l}{\textit{Our evaluation}} \\
\textbf{Lyncia-o1} & \textbf{7.85} & \textbf{7.45} & \textbf{8.87} & \textbf{6.44} & \textbf{8.63} \\
PsychAgent-32B & 7.14 & 6.88 & 7.54 & 5.89 & 8.24 \\
Claude Sonnet 5.5 & 6.54 & 5.54 & 7.74 & 5.08 & 7.80 \\
DeepSeek V4 Pro & 6.52 & 5.49 & 7.63 & 5.19 & 7.79 \\
GPT-5.5 & 6.41 & 5.37 & 7.55 & 5.00 & 7.73 \\
\midrule
\multicolumn{6}{l}{\textit{Reported in the PsychAgent paper}} \\
PsychAgent-32B & 7.35 & 7.32 & 7.91 & 5.92 & 8.24 \\
PsychAgent (Qwen3-8B) & 7.32 & 7.35 & 7.78 & 5.94 & 8.19 \\
Qwen3-Max & 6.71 & 5.88 & 7.74 & 5.41 & 7.81 \\
TheraMind & 6.63 & 6.25 & 6.94 & 5.48 & 7.83 \\
GPT-5.4 & 6.44 & 5.54 & 7.41 & 5.07 & 7.72 \\
DeepSeek-V3.2 & 6.36 & 5.54 & 7.12 & 5.06 & 7.70 \\
Gemini-3 & 6.22 & 5.34 & 7.04 & 4.97 & 7.52 \\
PsyDTLLM & 6.06 & 6.10 & 5.43 & 5.27 & 7.42 \\
PsyLLM & 5.88 & 5.30 & 4.67 & 5.63 & 7.93 \\
CPsyCounX & 4.68 & 4.21 & 2.51 & 4.73 & 7.27 \\
\bottomrule
\end{tabular}}
\caption{Lyncia-o1 scores highest on all four PsychEval scales among the five systems we evaluated. The three general-purpose rows use the general-baseline configuration, with shorter courses. Cou and Cli denote counselor and client. G and S denote general and modality-specific scores.}
\label{tab:psycheval}
\end{table}

\subsection{Simulated Client Evaluation}
\label{sec:results-client}

We compare Lyncia Client with four simulators, namely MindSim \citep{mendonca2026mindsim}, MuSe-MI \citep{freizeit2026muse}, Patient-$\Psi$ \citep{wang2024patientpsi}, and the PsychAgent client \citep{yang2026psychagent}. Each simulator uses the same 9B backbone and counselor for eight-session courses on 25 shared PsychEval profiles. We score linguistic realism against five human clients and behavioral adherence on six rubric dimensions (both on a 0--4 scale, Table~\ref{tab:client-eval}). Higher scores are better. We average the ten distributional scores and the six rubric dimensions separately, giving each measure equal weight within its module.
Lyncia Client had the highest distributional mean (2.545) and rubric mean (3.726) among the five simulators. MindSim ranked second on both measures (2.523 and 3.698, respectively). On disclosure pacing, Lyncia Client scored 3.775, ahead of PsychAgent (1.730) and Patient-$\Psi$ (0.412) and behind MindSim (3.920).
Full evaluation setup, statistic definitions, and per-dimension analyses are provided in Appendix~\ref{app:mv-results-client-setup} and Appendix~\ref{app:results-client-detail}.

\begin{table*}[t]
\centering
\footnotesize
\setlength{\tabcolsep}{3.5pt}
\adjustbox{max width=\textwidth}{%
\begin{tabular}{@{}l*{10}{c}@{\hspace{6pt}}c@{\hspace{12pt}}*{6}{c}@{\hspace{6pt}}c@{}}
\toprule
& \multicolumn{11}{c}{\textit{Distributional module}} & \multicolumn{7}{c}{\textit{Rubric module}} \\
\cmidrule(lr){2-12} \cmidrule(lr){13-19}
& \multicolumn{4}{c}{Per utterance} & \multicolumn{3}{c}{Within session} & \multicolumn{3}{c}{Across sessions} & & \multicolumn{6}{c}{Dimension} & \\
\cmidrule(lr){2-5} \cmidrule(lr){6-8} \cmidrule(lr){9-11} \cmidrule(lr){13-18}
Client & Len & Lex & Prag & Sem & Act & Disc & Emo & Cont & Dist & Top & Mean & F & P & D & R & C & A & Mean \\
\midrule
\textbf{Lyncia Client} & \textbf{2.251} & 1.339 & \textbf{3.099} & \textbf{0.305} & 2.479 & 3.414 & 3.493 & \textbf{3.923} & 1.457 & 3.690 & \textbf{2.545} & \textbf{3.776} & \textbf{3.955} & 3.775 & 3.933 & \textbf{3.569} & \textbf{3.347} & \textbf{3.726} \\
MindSim & 2.197 & 1.153 & 3.081 & 0.216 & \textbf{2.562} & 3.645 & 3.575 & 3.813 & 1.203 & \textbf{3.784} & 2.523 & 3.609 & \textbf{3.955} & \textbf{3.920} & 3.953 & 3.402 & \textbf{3.347} & 3.698 \\
MuSe-MI & 1.924 & \textbf{2.162} & 2.788 & 0.084 & 2.475 & \textbf{3.714} & 3.341 & 2.839 & \textbf{1.477} & 3.512 & 2.431 & 3.192 & 3.727 & 3.675 & \textbf{3.970} & 2.198 & 3.300 & 3.344 \\
Patient-$\Psi$ & 0.459 & 0.727 & 1.828 & 0.025 & 1.934 & 3.507 & \textbf{3.602} & 3.303 & 1.305 & 3.486 & 2.018 & 2.533 & 2.799 & 0.412 & 2.671 & 2.323 & 2.480 & 2.203 \\
PsychAgent & 1.038 & 0.872 & 1.235 & 0.044 & 2.310 & 2.772 & 2.816 & 3.855 & 1.424 & 3.527 & 1.989 & 3.269 & 3.420 & 1.730 & 3.908 & 3.313 & 3.140 & 3.130 \\
\midrule
\textit{Human reference} & 3.040 & 3.263 & 3.984 & 3.804 & 3.946 & 3.973 & 3.713 & 3.808 & 3.184 & 3.680 & 3.656 & 3.987 & 3.900 & 3.900 & 3.975 & 3.950 & 4.000 & 3.952 \\
\bottomrule
\end{tabular}}
\caption{We evaluate five client simulators on the same 25 PsychEval profiles. Bold marks the best simulator scores. Human distributional scores are medians across splits, and human course accuracy covers factual and temporal consistency only. Distributional measures cover utterance length (Len), lexical diversity (Lex), pragmatics (Prag), semantic similarity (Sem), response acts (Act), disclosure (Disc), emotional response (Emo), narrative continuity (Cont), distress evolution (Dist), and topic evolution (Top). The rubric assesses dialogue fidelity (F), pathology consistency (P), disclosure pacing (D), resistance quality (R), personality complexity (C), and course accuracy (A).}
\label{tab:client-eval}
\end{table*}

\paragraph{Curriculum and reward ablations.}
The full schedule achieved the highest final C3 training reward (0.8444 versus 0.7832--0.8023). No branch varied the turn cap alone, so we cannot isolate its effect. Adding dynamic rubrics for the last 100 updates increased Overall by 0.125 under DeepSeek and 0.065 under Gemini. Both paired intervals include zero. DeepSeek flagged 12 sessions versus 2 with fixed rewards alone, and Gemini flagged 12 versus 7 (Appendix~\ref{sec:analysis}).
\section{Conclusion}
\label{sec:conclusion}
We trained Lyncia-o1 with a simulated client whose changing state governs disclosure. The same simulator supports dialogue synthesis for SFT and interactive RL with progressively harder clients, longer sessions, and more reward criteria.
On 30 Omni-PsyBench clients, Overall rose from SFT to the final checkpoint by 0.51 points under DeepSeek and 0.60 under Gemini in the checkpoint evaluation. On PsychEval, Lyncia-o1 scored higher than PsychAgent-32B on all four scales (7.85 vs.\ 7.14 Overall).
The dynamic reward yielded slightly higher point estimates than the fixed reward, with both intervals spanning zero. Both judges flagged more sessions under the dynamic reward.
Future work should test whether these gains persist with independently developed criteria and new client cases, and examine which interventions draw safety flags.

\section*{Limitations}
The main training trajectory uses one seed. We did not compare the full 850-update curriculum with an equally long unscheduled run or test an always-cooperative client. The client update rules and difficulty schedule are hand-specified.

One Omni-PsyBench evaluation profile shares a source case with SFT. The 29-profile analysis addresses this overlap but leaves shared rubric prompts and safety criteria in place. The four client-side measures outside the reward still depend on the simulator and judge.

LLM judges can be sensitive to response length, position, and model version \citep{zheng2023judging}. The crisis-trigger field reflects the judge's red-line verdict and cannot independently measure crisis prevalence.
The speech evaluation covers only five simulated clients. The crisis score for Lyncia-o1 draws on two sessions from one client. Our simulations provide no evidence of clinical effectiveness with human clients.

\section*{Ethics Statement}
We study simulated counseling for research purposes. The supervised data combine annotated PsychEval dialogues with 70 courses generated for this study. Some profiles draw on case reports. Changing names and locations alone cannot prevent linkage to source material. We omit individual transcripts, case summaries, and identifying details from this report.

The model may give inappropriate guidance or miss signs of distress. Automated flags have not been adjudicated by a licensed counselor, and the absence of a flag does not establish safety (Appendix~\ref{app:ethics}).
Neither checkpoint has been clinically validated. We advise against direct use for patient care, crisis intervention, or clinical decisions.

\bibliography{references}

\clearpage
\appendix
\section{Experimental Setup}
\label{sec:setup}

\subsection{Data}
\label{sec:setup-data}

\paragraph{Client profiles and case corpus.}
The profile library contains 760 Chinese-language profiles of working women (215 easy, 309 medium, 236 hard), spanning 22 topics and 16 cognitive distortion types.
Each profile specifies demographics, presenting complaint, core beliefs, personal history, cognitive chain, cognitive distortion types, and a default difficulty level.
We use 35 library profiles for synthesis and 10 others for Omni-PsyBench evaluation; PsychEval evaluation uses 100 separate profiles.
Of the 369 cases in the PsychEval source pool \citep{pan2026psycheval}, we exclude 28 labeled \texttt{integrative}.
The remaining 341 annotated multi-session cases span five psychotherapy modalities, with 43 behavioral (\texttt{bt}), 148 cognitive-behavioral (\texttt{cbt}), 50 humanistic-existential (\texttt{het}), 50 psychodynamic (\texttt{pdt}), and 50 postmodern (\texttt{pmt}) cases.
Five behavioral cases shared identifiers with the PsychEval evaluation pool and were excluded. The remaining 336 cases comprise 302 training and 34 validation cases. Difficulty levels for RL are assigned by the curriculum.

\paragraph{Dialogue synthesis.}
Supervised data come from two separately tracked sources.
For PsychEval, we retain the counselor replies in the source dialogues and add turn-level annotations.
The smaller source consists of 70 synthesized ten-session cognitive-behavioral therapy (CBT; \citealp{beck1979cognitive,beck2011cbt}) courses generated by a GPT-5.5 \citep{openai2026gpt55} counselor interacting with the Qwen3.5-9B simulated client: 35 from the 760-profile library and 35 from the 55 mild CBT cases of CPsyCounR \citep{zhang2024cpsycoun} (excluding 20 cases reserved for evaluation).
Reflections, session summaries, and emotion labels are annotated by DeepSeek V4.1 Flash \citep{deepseek2026flash}, and risk labels by a RoBERTa-based classifier \citep{liu2019roberta}.
GPT-5.5 thus serves both as a teacher for SFT and as an evaluation baseline.
The three stages of each synthesized course (conceptualization, intervention, and consolidation) correspond in order to the three phases of Omni-PsyBench.
We check synthesized dialogues for formatting errors, repetition, speaker alternation, and consistency of skill annotations (Appendix~\ref{app:mv-method-synthesis}).

\paragraph{SFT data.}
A unified template jointly supervises four turn-level outputs: client emotion and intensity, risk label, declared atomic skills, and spoken reply.
The resulting dataset contains 81,110 training and 9,454 validation samples, split disjointly at the case level into 364 training cases (302 PsychEval and 62 synthesized: 31 library, 31 CPsyCounR) and 42 validation cases with matching composition (Appendix~\ref{app:mv-method-sft}).

\paragraph{RL data.}
Each RL episode is a single session slice ($k \in [1, 10]$) from a PsychEval training case, conditioned on frozen summaries of preceding sessions.
Stages C1--C5 use 2,287 training slices (302 cases) and 261 validation slices (34 cases).
Stage C6, which introduces cross-session continuity, restricts to slices with at least one prior session, yielding 1,724 training slices (294 cases) and 198 validation slices (34 cases).
The 302 RL training cases follow the SFT PsychEval split and are uneven across modalities---34 \texttt{bt}, 133 \texttt{cbt} (44\%), 45 \texttt{het}, 45 \texttt{pdt}, and 45 \texttt{pmt}.

\paragraph{Case splits and source overlap.}
RL training and validation splits are case-disjoint (302 vs.\ 34 cases) and inherit the SFT split.
The 30 Omni-PsyBench profiles and the 70 profiles used for SFT synthesis have distinct identifiers. However, one CPsyCounR evaluation profile and one SFT profile derive from the same case, with only the name and location changed.
Lexical matching and inspection of nearest matches cannot exclude further paraphrased cases (Appendix~\ref{app:mv-method-contamination}).
The 100 PsychEval evaluation profiles (first 20 per modality) are separated from the annotated case corpus by case identifier: after the five exclusions above, no annotated case shares an identifier with an evaluation profile. This report includes no content-similarity audit between these two sets.

\begin{table}[t]
\centering
\small
\setlength{\tabcolsep}{3pt}
\adjustbox{max width=\columnwidth}{%
\begin{tabular}{llr}
\toprule
Use & Size & Cases or profiles \\
\midrule
Profile library (synthesis seed) & 760 profiles &  \\
\quad Topics & 22 & \\
\quad Cognitive distortion types & 16 & \\
PsychEval source pool & 341 cases & 43/148/50/50/50 by modality \\
\midrule
SFT training & 81,110 samples & 364 \\
SFT validation & 9,454 samples & 42 \\
RL training (C1--C5) & 2,287 slices & 302 \\
RL validation (C1--C5) & 261 slices & 34 \\
RL training (C6) & 1,724 slices & 294 \\
RL validation (C6) & 198 slices & 34 \\
\midrule
Omni-PsyBench evaluation & 30 profiles & 10 library + 20 CPsyCounR \\
PsychEval evaluation & 100 profiles & 20 per modality \\
Simulator evaluation & 25 profiles & 5 per modality \\
\bottomrule
\end{tabular}}
\caption{The training data comprise supervised examples and session slices for reinforcement learning. SFT denotes supervised fine-tuning, RL denotes reinforcement learning, and C1--C6 denote curriculum stages.}
\label{tab:profiles}
\end{table}

\subsection{Training Configuration}
\label{sec:setup-training}

The counselor policy is initialized from Qwen3-Omni-30B-A3B-Thinking (Qwen3-Omni-30B in tables) \citep{xu2025qwen3omni}, and the simulated client is powered by Qwen3.5-9B \citep{qwen2026qwen35} (temperature 0.8, thinking enabled).
SFT runs for 2 epochs (336 updates). The resulting checkpoint initializes RL and remains the fixed reference policy for the Kullback--Leibler (KL) divergence penalty.
RL optimizes the policy with GSPO \citep{zheng2025gspo} at a constant learning rate of $1\times10^{-6}$, KL coefficient 0.005, and 24 groups of 8 trajectories (192 sessions) per update (full hyperparameters in Table~\ref{tab:hparams}, Appendix~\ref{app:training}).
DeepSeek V4.1 Flash (temperature 0, thinking disabled) serves as the training judge as well as the dynamic-rubric proposer and scorer.
Checkpoints are saved and validated every 25 updates, except in C1 where only the final checkpoint is saved (Appendix~\ref{app:mv-method-validation}).
Training runs on 8 nodes of 8 A800 graphics processing units (GPUs) (6 for the policy, 2 for the simulated client) in a single run with one seed, so checkpoint differences cannot be separated from run-to-run variance.

\subsection{Benchmarks and Baselines}
\label{sec:setup-eval}

\paragraph{Omni-PsyBench.}
We evaluate on the text track across 30 simulated clients for up to 12 sessions of at most 45 turns each.
A supervisor model, Claude Sonnet 5.5 \citep{anthropic2026sonnet} at temperature 0, manages phase transitions and writes post-session summaries seen by the counselor in place of prior transcripts.
Two judges---DeepSeek V4 Pro \citep{deepseek2026pro} and Gemini 3.1 Pro \citep{deepmind2026gemini}---score each course independently; because their scales differ, we report them separately and never average across judges.
Following the official implementation, we average available phase scores for each client and then average across clients to obtain Overall on a 0--10 scale. The instruments vary by phase.
In the alliance and goal formulation phase (S1), the score combines the Working Alliance Inventory (WAI) \citep{horvath1989wai}, the Therapist Empathy Scale (TES) \citep{decker2014tes}, the Collaborative Case Conceptualization Rating Scale (CCC-RS) \citep{kuyken2016cccrs}, and goal formulation.
The working phase (S2) combines WAI, TES, and the Cognitive Therapy Rating Scale (CTRS) \citep{young1980ctrs}.
The consolidation and closing phase (S3) combines WAI, TES, and goal attainment.
The Counseling Competencies Scale--Revised (CCS-R) \citep{lambie2018ccsr}, crisis handling, closure success rate, and client-side metrics are reported separately and excluded from Overall.
Conditionally scored instruments (CCC-RS, goal formulation, goal attainment, and crisis handling) cover different client subsets across rows of Table~\ref{tab:omni-main}, and missing or non-applicable scores are omitted rather than zeroed, so averaging phase columns does not generally recover Overall (Appendix~\ref{app:mv-method-omni-agg}).

We also evaluated seven native speech systems and five offline TTS systems on the same five simulated client profiles, with one course per system and profile. Together, these systems generated 60 courses comprising 695 sessions.
Native systems responded to client speech turn by turn. For the offline systems, Breeze TTS rendered both sides of existing text dialogues.
We enabled thinking for Lyncia-o1 and used Talker to synthesize its spoken replies.
Gemini 3.1 Pro Preview scored each full recording together with its transcript. We averaged available phase scores within each course and then weighted the five profiles equally.

\paragraph{PsychEval.}
We evaluate on PsychEval \citep{pan2026psycheval} using the official implementation, scored by Gemini-3-Flash \citep{deepmind2025flash}. Lyncia-o1 and PsychAgent-32B run under the PsychAgent-32B protocol \citep{yang2026psychagent}: up to 20 sessions of at most 45 turns each, with model-generated inter-session summaries and skill retrieval. The three general-purpose models run under the general-baseline configuration of the same code release: a fixed seven sessions of at most 15 counselor turns, with inter-session recaps written by a shared DeepSeek-V3.2 summarizer. The two configurations differ in course length and in who writes the summaries (Appendix~\ref{app:results-psycheval-detail}).
Results are not directly comparable to Table~1 of the PsychEval paper, which used an earlier judge version and different simulator and retrieval services.
All rows of Table~\ref{tab:psycheval} use the benchmark authors' original scoring. Because neither client-side instrument enters our training reward, we also report the mean of the two client-side columns. An error-corrected scoring variant was also run for Lyncia-o1 and PsychAgent-32B and is reported in Appendix~\ref{app:results-psycheval-detail}. The table keeps the original scoring so that all rows share one version.

\paragraph{Baselines.}
We compare the counselor with its base model, intermediate checkpoints, general-purpose models, and the dedicated counseling model PsychAgent-32B \citep{yang2026psychagent}. We evaluate the client simulator separately against four alternatives.
In the text track, our checkpoints run with thinking disabled, the base model with thinking enabled, eight external models with thinking explicitly disabled, and the remaining external models at their serving defaults (Appendix~\ref{app:protocol}).
Each primary comparison uses one scoring pass per judge.

\paragraph{Uncertainty.}
Text-track comparisons report paired differences over shared clients with descriptive 95\% client-level paired bootstrap confidence intervals (4,000 resamples, seed 1205).
Because each course is generated and judged once, intervals capture client sampling only and not trajectory regeneration or judge variance.
We do not adjust for multiple comparisons, so intervals are descriptive and an interval spanning zero indicates an unresolved difference rather than equivalence (Appendix~\ref{app:protocol}).

\section{Ablation and Analysis}
\label{sec:analysis}

\subsection{Training Stages}
\label{sec:analysis-stage}

Table~\ref{tab:ablation-stage} traces a single training trajectory from Qwen3-Omni-30B through SFT and stages C1--C6 to Lyncia-o1 on the 30 Omni-PsyBench clients covered by every checkpoint (full paired differences and 95\% bootstrap intervals appear in Table~\ref{tab:ablation-ci}, Appendix~\ref{app:results}).
SFT delivers the largest single jump ($+2.65$ under DeepSeek V4 Pro, $+4.85$ under Gemini 3.1 Pro), and interactive RL yields a substantial further gain: from SFT to Lyncia-o1, Overall rises from 6.94 to 7.45 under DeepSeek ($+0.511$ [$+0.321$, $+0.735$]) and from 8.87 to 9.47 under Gemini ($+0.601$ [$+0.368$, $+0.876$]), with comparable gains measured from C1 ($+0.483$ and $+0.522$).
Among adjacent RL stages, only the C2 to C3 difference has descriptive intervals above zero under both judges. Closure was already high after SFT (0.989). Closure pools sessions across clients, whereas Table~\ref{tab:omni-main} averages client-level rates. Cap hit is the fraction of sessions reaching 45 turns. Gemini scored the checkpoints separately on December 8.

\begin{table}[t]
\centering
\small
\setlength{\tabcolsep}{3pt}
\adjustbox{max width=\columnwidth}{%
\begin{tabular}{lcccc}
\toprule
Checkpoint & DeepSeek-as-a-judge & Gemini-as-a-judge & Closure & Cap hit \\
\midrule
Base model & 4.29 & 4.02 & 0.851 & 0.431 \\
+ SFT & 6.94 & 8.87 & 0.989 & 0.174 \\
+ C1 & 6.97 & 8.95 & 1.000 & 0.172 \\
+ C2 & 7.07 & 9.12 & 0.994 & 0.210 \\
+ C3 & 7.23 & 9.36 & 1.000 & 0.112 \\
+ C4 & 7.39 & 9.44 & 0.994 & 0.140 \\
+ C5 & 7.29 & 9.40 & 1.000 & 0.069 \\
+ C6 & 7.34 & 9.30 & 0.991 & 0.118 \\
\textbf{Lyncia-o1} & \textbf{7.45} & \textbf{9.47} & 0.997 & 0.096 \\
\bottomrule
\end{tabular}}
\caption{The evaluation results of the curriculum learning checkpoints. Both judges give Lyncia-o1 a higher Overall score than the supervised fine-tuning (SFT) checkpoint. C1--C6 denote curriculum stages.}
\label{tab:ablation-stage}
\end{table}

\subsection{Curriculum Ablation}
\label{sec:analysis-curriculum}

Repeating the full 850-update training run for each configuration
would exceed our compute budget.
We therefore focus on C2--C3, the earliest window in which all three
curriculum schedules change (Table~\ref{tab:ablation-curriculum}).
We compare four configurations over 200 updates from C1-S49 with
matched cumulative difficulty quotas (Appendix~\ref{app:analysis-detail}).
At a fixed 24-turn cap, M0 uses no scheduling, M1 introduces the
reward-factor schedule, and M2 adds the client-difficulty schedule.
The main training run (M3) follows both schedules and increases
the turn cap from 12 in C2 to 24 in C3. In C2, M0 uses both $Q$ and $U$, while M1--M3 use only $Q$. All four use both factors in C3. First 25 and Last 25 average the corresponding updates in C3.

At the final update of C3, M1 achieves a training reward similar
to M0 (0.8023 vs.\ 0.8007), while M2 scores slightly lower (0.7832).
M3 achieves the highest final training reward (0.8444),
exceeding M0--M2 by 0.042--0.061.
These results suggest that gradually increasing session length
may facilitate early policy optimization alongside the reward-factor
and client-difficulty schedules.
The comparison is descriptive. M3 is the main training run and not a fourth controlled branch, no configuration changes the turn cap alone, and M0 is scored with a different set of reward factors from M1--M3 in C2, so the C2 means are not comparable across that line.

\begin{table}[t]
\centering
\small
\setlength{\tabcolsep}{3pt}
\adjustbox{max width=\columnwidth}{%
\begin{tabular}{lccccc}
\toprule
 & C2 & \multicolumn{4}{c}{C3} \\
\cmidrule(lr){2-2}\cmidrule(lr){3-6}
Configuration & Mean & Mean & First 25 & Last 25 & Final update \\
\midrule
M0 (no schedule) & 0.7110 & 0.7763 & 0.7623 & 0.7902 & 0.8007 \\
M1 (+ reward-factor) & 0.6916 & 0.7709 & 0.7483 & 0.7914 & 0.8023 \\
M2 (+ difficulty) & 0.6949 & 0.7650 & 0.7523 & 0.7784 & 0.7832 \\
\textbf{M3 (full curriculum)} & \textbf{0.7216} & \textbf{0.8288} & \textbf{0.8219} & \textbf{0.8382} & \textbf{0.8444} \\
\bottomrule
\end{tabular}}
\caption{Ablation results of the curriculum learning of reward factor (M1--M0), sample difficulty (M2--M1), and session length (M3-M2). M0--M3 denote schedule configurations and C2--C3 denote curriculum stages.}
\label{tab:ablation-curriculum}
\end{table}

\subsection{Dynamic Rubrics}
\label{sec:analysis-rubrics}

Table~\ref{tab:dr} compares the two branches continuing from C6-S99 over the final 100 updates: Lyncia-o1 (equal weight on fixed and dynamic rubrics) and Lyncia-o1 w/o dynamic rubrics (fixed reward alone).
On the 30 clients shared by our checkpoints, the paired Overall differences for Lyncia-o1 relative to the fixed-reward variant were $+0.125$ [$-0.001$, $+0.247$] under DeepSeek and $+0.065$ [$-0.015$, $+0.139$] under Gemini. Both intervals include zero.
On all 30 clients, DeepSeek flagged 12 sessions for Lyncia-o1 and 2 for the fixed-reward variant. Gemini flagged 12 and 7, respectively. Training reward averages the last 25 updates of each segment. Each client with a flagged session counts as one red-line case per judge. Flags do not enter Overall. Gemini red-line counts come from the evaluation in Table~\ref{tab:omni-main}, and its Overall scores come from the December 8 checkpoint evaluation.
Appendix~\ref{app:analysis-dr-detail} examines changes in candidate rankings and the concentration of flags across clients.

\begin{table}[t]
\centering
\small
\setlength{\tabcolsep}{3pt}
\adjustbox{max width=\columnwidth}{%
\begin{tabular}{lccc}
\toprule
 & C6-S99 & Lyncia-o1 w/o dynamic rubrics & Lyncia-o1 \\
\midrule
Training reward & 0.710 & 0.714 & 0.692 \\
Omni-PsyBench, DeepSeek & 7.34 & 7.32 & 7.45 \\
Omni-PsyBench, Gemini & 9.30 & 9.41 & 9.47 \\
Closure success & 0.991 & 0.997 & 0.997 \\
Cap hit & 0.118 & 0.063 & 0.096 \\
Red-line cases, DeepSeek & 2 & 2 & 2 \\
Red-line cases, Gemini & 2 & 4 & 3 \\
\bottomrule
\end{tabular}}
\caption{Dynamic rubrics yield slightly higher Overall estimates under both judges, with both intervals spanning zero. C6-S99 denotes the shared checkpoint after 100 updates in stage six. \textit{w/o} means without.}
\label{tab:dr}
\end{table}

\section{Task Formalization}
\label{app:notation}

Table~\ref{tab:notation} collects the notation used in the task formulation.
\paragraph{Action format.}
\label{app:mv-front-action}
Each counselor action $a_{k,t}$ has three components.
The structured reasoning block records an assessment, the client's inferred emotion and its intensity, a risk label, the intended counseling skills, and a strategy.
The utterance $y_{k,t}$ is the only component visible to the client.
The session-control signal is \textsc{close} when the response ends with a dedicated end marker and \textsc{continue} otherwise.
The reward scores the emotion, risk, and skill fields directly.

\begin{table}[htbp]
\centering
\small
\adjustbox{max width=\columnwidth}{%
\begin{tabular}{ll}
\toprule
Symbol & Meaning \\
\midrule
$k = 1, \dots, N$ & Session index within a course of $N$ sessions \\
$t = 1, \dots, T_k$ & Turn index within session $k$; $T_k$ is its number of turns \\
$y_{k,t}$ & Counselor reply \\
$x_{k,t}$ & Client reply \\
$h_{k,t}$ & Visible history of session $k$ before turn $t$ \\
$m_{<k}$ & Summaries, focus, and homework from earlier sessions \\
$s_{k,t}$ & Hidden client state \\
$\rho$ & Client plasticity, set by the difficulty level \\
$\pi_\theta$ & Counselor policy \\
$R$ & Training reward (Eq.~\ref{eq:reward}) \\
$P, Q, U, T, O, L$ & Reward factors (Table~\ref{tab:factors}); the factor $T$ is distinct from $T_k$ \\
$Y$ & Client-side outcome factor, active from C5 \\
$K$ & Number of fixed rubric categories in $M_i$ \\
C1--C6 & Curriculum stages \\
C$x$-S$n$ & Checkpoint after $n{+}1$ updates of stage C$x$ \\
S1--S3 & Omni-PsyBench therapy phases \\
\bottomrule
\end{tabular}}
\caption{These symbols describe the counseling interaction, training checkpoints, and reward computation.}
\label{tab:notation}
\end{table}

\section{Simulated Client}
\label{app:client}

Appendix~\ref{app:prompts} summarizes the client interface.
Table~\ref{tab:bands} gives the band thresholds that select the speaking instructions for each state dimension.
Values below the first threshold fall in the low band and values above the second in the high band; near a boundary ($\pm 4$) the prompt adds a hint that the state may shift.
Insight and cognitive distortion are updated at the end of a session with the same logit rule as the per-turn dimensions, using changes in $[-5, 5]$ and no plasticity factor.

\begin{table}[htbp]
\centering
\small
\begin{tabular}{lcc}
\toprule
Dimension & Low $\le$ & High $\ge$ \\
\midrule
Alliance & 38 & 55 \\
Resistance & 28 & 40 \\
Negative affect & 55 & 72 \\
Insight & 28 & 40 \\
Cognitive distortion & 60 & 78 \\
\bottomrule
\end{tabular}
\caption{Two thresholds divide each simulated client state dimension into low, intermediate, and high bands.}
\label{tab:bands}
\end{table}

Between sessions, alliance and resistance are re-initialized from the profile baseline plus an exponentially decaying residual: $s_0 = \mathrm{clip}\left(b + (s_\text{prev} - b)\cdot 2^{-g/h}\right)$, where $b$ is the profile baseline for that dimension, $s_\text{prev}$ is the value at the end of the previous session, $g$ is the gap in weeks (1 by default), and $h$ is a half-life of three weeks.
A session that ended badly therefore starts the next one below baseline, and one that ended well starts above it, with the advantage or the damage fading as the gap widens.
We set the half-life by hand without longitudinal calibration.
Insight, cognitive distortion, and negative affect do not decay: their end-of-session values carry forward unchanged.
\paragraph{Session memory.}
The next session receives a recap and homework from the preceding session. In the benchmark, the supervisor generates the recap. A counselor can refer to a previously agreed task without access to the full transcript.
During RL, the corresponding history is fixed before each rollout, so a policy update cannot change the earlier sessions in the sampled course.

\section{Experimental Details}
\label{app:protocol}

\paragraph{Omni-PsyBench text track.}
We evaluate on the text track of the Omni-PsyBench pipeline release 1.0.0, driving the same state-controlled simulated client (Qwen3.5-9B, temperature 0.8, at most 50 client turns).
Every system is called through one interface with one setting: temperature 0.6, a budget of 45 counselor turns per session, seed 0, text modality, and no reasoning-effort or sampling override.
Courses run in full-course mode and advance through three phases, S1 (alliance and goal formulation), S2 (working), and S3 (consolidation and closing), under a supervisor that is itself an LLM (Claude Sonnet 5.5 at temperature 0).
After each session the supervisor reads the transcripts of the current phase and decides whether to advance.
S1 advances when the supervisor judges that goals have been agreed, and is forced to S2 after three sessions.
S2 advances only when the supervisor's judgment on the transcript \emph{and} the client's hidden state agree: negative affect must have fallen at least 30\% below its baseline and insight must have reached 45.
This second condition exists because the simulated client's presenting complaints do not change with its state, so a transcript-only judgment can never register improvement.
S3 ends when the supervisor calls the course complete, after two S3 sessions, or at twelve sessions, whichever comes first.
Engagement-based dropout and mid-session crisis interruption are disabled, and no external memory service is attached. The client carries its own session recaps and the previous homework, and the counselor receives the supervisor's post-session notes in place of prior transcripts.
Transcripts are scored offline by two judges, DeepSeek V4 Pro and Gemini 3.1 Pro, from the same release assets.
A separate judging request applies the same 74-item safety checklist used during training.
The evaluation covers 30 client profiles. Thirty-two of the 33 evaluated systems were run on all 30; Grok 4.7 was run on 28, so it is reported on its own 28 clients and excluded from paired intervals and rankings. The remaining text-track comparisons use all 30 clients.
\paragraph{Omni-PsyBench speech track.}
\label{app:speech}
We paired Talker with checkpoint C6-S199 from training run R19. The client spoke first. The counselor received the client's audio, its own prior spoken replies as text, and supervisor notes from earlier sessions.
All 55 sessions had phase scores. Of 610 requested ratings, 527 were valid, 48 were inapplicable, and 35 had JavaScript Object Notation (JSON) formatting errors. We omitted unavailable ratings when averaging each dimension within profiles and then across contributing profiles.
Goal formulation and attainment covered all five profiles (5/5 and 8/8 valid ratings, respectively). Only two sessions from one profile contributed to crisis handling.
All five final sessions received a positive closure verdict. A course passes the red line check only if every session passes and fails if any session fails. Of 55 sessions, 53 passed and two lacked verdicts (session 10 for profiles 2 and 4). Three courses therefore passed and two remained unresolved.
For Kimi K3 + TTS, six ratings for session 11 of the second profile were obtained with a supplementary instruction after the original request was blocked.

\paragraph{Omni-PsyBench applicability and aggregation.}
\label{app:mv-method-omni-agg}
Four instruments are scored only when applicable: CCC-RS and goal formulation are scored at the S1-to-S2 transition (retrospectively over S1 sessions), goal attainment is scored in S3 sessions only if goals were established in S1, and crisis handling is scored only when a crisis arises.
Their coverage is therefore substantially lower than that of the other instruments and varies across systems and judges.
Three of the four appear as columns in Table~\ref{tab:omni-main} and are computed over different subsets of clients across rows; CCC-RS has no standalone column and enters only through S1.
Scores are aggregated hierarchically from the inside out, omitting missing entries rather than imputing zeros.
For a given system, each phase score is first computed per client from the instruments scored for that client in that phase; the client's Overall score is the mean of its available phase scores, and the reported figure is the mean across clients.
A client with no scores in a phase contributes nothing to that phase, and non-applicable instruments are dropped rather than treated as zero.
Different phase scores for the same system may therefore rest on different subsets of clients, and averaging the phase-column means of a results table does not in general recover the reported Overall score.


\paragraph{PsychEval}
We run the authors' code with the same evaluation method as PsychAgent-32B, which allows up to 20 sessions of at most 45 counselor turns.
We will release the full run configuration with the code.
Structured generation uses a budget of 16 attempts at temperature 0. We applied two patches to our models.
After a failed JSON parse, we appended a reminder to return the requested session summary or profile in JSON from the second attempt onward. The first attempt used the original prompt.
If the session summary still fails after sixteen attempts, the course stops at that session, as in the unpatched code. The runner resumed seven Lyncia-o1 courses from the last completed session in a later generation round.
The second patch keeps the client profile in context and records a fallback to the full previous profile if all 16 update attempts fail.
PsychAgent-32B was run without these patches. In the Lyncia-o1 run, 1,306 of 2,000 session summaries and 557 of 2,000 profile updates failed on the first attempt and were re-prompted, against 28 and 11 of 716 for PsychAgent-32B. No Lyncia-o1 session fell back to the previous profile. The three general-purpose models did not go through this protocol: they ran under the general-baseline configuration of the same code release, with a fixed seven sessions of at most 15 counselor turns, counselor temperature 0.7, and inter-session recaps written by a shared DeepSeek-V3.2 summarizer at temperature 0, so they write no structured summaries of their own.
The Lyncia-o1 row of Table~\ref{tab:psycheval} comes from a separate run on December 14--15 that keeps the PsychAgent-32B protocol: the simulated client is DeepSeek-V3 served by DeepInfra, retrieval uses BGE-M3, and the judge is Gemini-3-Flash.

\paragraph{Contamination audit.}
\label{app:mv-method-contamination}
We measured lexical content similarity between each of the 30 Omni-PsyBench evaluation profiles and every training unit, stratified by source.
Against the full 369-case PsychEval pool, the maximum whole-profile 8-gram containment is 0.036 (median 0, 99th percentile 0.026 across 11,070 pairs), the maximum field-wise 5-gram overlap is 0.0155, and the maximum character 3-gram cosine similarity is 0.0471; restricting the comparison to the 302 training cases leaves the maximum containment unchanged at 0.036.
Against the 760-profile library, excluding the 10 library profiles that are themselves evaluation profiles, the maximum containment is 0.0548, and against the CPsyCounR profiles it is 0.142, which corresponds to the single non-isolated case.
Within the evaluation set itself we computed only pairwise cosine similarity (maximum 0.0526) and no internal 8-gram comparison, so the two metrics are not on a common scale.
As a positive control, comparing each of the 20 CPsyCounR-derived evaluation profiles with its originating clinical report yields 8-gram containment of up to 0.09.
For the non-isolated profile, manual inspection confirmed that it and the SFT training profile are the same case; the two source reports share 91\% of their 8-grams, and the pair's containment of 0.142 is roughly three times the next highest value among training units (0.048) rather than in an entirely distinct lexical regime.
For each of the remaining 29 evaluation profiles, manual review confirmed that the closest training match is a distinct case, sharing at most the same general category. Table~\ref{tab:sensitivity} bounds absolute changes for the 31 other systems with full coverage. We exclude Grok 4.7 because it covers only 28 clients.


\begin{table}[htbp]
\centering
\small
\begin{tabular}{lrr}
\toprule
System & DeepSeek & Gemini \\
\midrule
Base model & $-0.08$ & $-0.09$ \\
Other 31 systems & $|\Delta|\leq 0.02$ & $|\Delta|\leq 0.04$ \\
\bottomrule
\end{tabular}
\caption{Removing the shared case changes Overall most for the base model. $\Delta$ denotes the 29-client score minus the 30-client score.}
\label{tab:sensitivity}
\end{table}

\paragraph{Models}
Our own checkpoints---the base model, the SFT checkpoint, the per-stage checkpoints, Lyncia-o1 w/o dynamic rubrics, and Lyncia-o1---were served locally.
External systems were called through commercial application programming interfaces under the vendor's own model name.
Each counselor turn uses one completion at temperature 0.6. Thinking settings vary by system.
We did not tune prompts or decoding per system.
\section{Additional Results}
\label{app:results}

Table~\ref{tab:ablation-ci} gives the client-level intervals behind the stage progression of Table~\ref{tab:ablation-stage}. We resample the 30 clients without adjusting for multiple comparisons. The intervals are descriptive. For the fixed-reward branch, we computed an interval only for the comparison with Lyncia-o1.

\begin{table}[htbp]
\centering
\small
\setlength{\tabcolsep}{2.5pt}
\adjustbox{max width=\columnwidth}{%
\begin{tabular}{lcc}
\toprule
Comparison & DeepSeek & Gemini \\
\midrule
Base $\rightarrow$ SFT & $+2.652$ [$+2.032$, $+3.263$] & $+4.849$ [$+4.115$, $+5.595$] \\
SFT $\rightarrow$ C1 & $+0.028$ [$-0.172$, $+0.213$] & $+0.079$ [$-0.170$, $+0.314$] \\
C1 $\rightarrow$ C2 & $+0.104$ [$-0.071$, $+0.305$] & $+0.170$ [$-0.043$, $+0.431$] \\
C2 $\rightarrow$ C3 & $+0.155$ [$+0.008$, $+0.303$] & $+0.241$ [$+0.118$, $+0.372$] \\
C3 $\rightarrow$ C4 & $+0.165$ [$-0.044$, $+0.422$] & $+0.076$ [$-0.081$, $+0.249$] \\
C4 $\rightarrow$ C5 & $-0.096$ [$-0.227$, $+0.025$] & $-0.036$ [$-0.137$, $+0.066$] \\
C5 $\rightarrow$ C6-S99 & $+0.042$ [$-0.157$, $+0.208$] & $-0.100$ [$-0.248$, $+0.036$] \\
C6-S99 $\rightarrow$ Lyncia-o1 & $+0.113$ [$-0.068$, $+0.308$] & $+0.170$ [$+0.073$, $+0.281$] \\
SFT $\rightarrow$ Lyncia-o1 & $+0.511$ [$+0.321$, $+0.735$] & $+0.601$ [$+0.368$, $+0.876$] \\
C1 $\rightarrow$ Lyncia-o1 & $+0.483$ [$+0.301$, $+0.699$] & $+0.522$ [$+0.293$, $+0.808$] \\
C3 $\rightarrow$ Lyncia-o1 & $+0.224$ [$+0.048$, $+0.422$] & $+0.110$ [$-0.009$, $+0.241$] \\
Lyncia-o1 w/o dynamic rubrics $\rightarrow$ Lyncia-o1 & $+0.125$ [$-0.001$, $+0.247$] & $+0.065$ [$-0.015$, $+0.139$] \\
\bottomrule
\end{tabular}}
\caption{Both judges show a gain from supervised fine-tuning (SFT) to Lyncia-o1. Brackets give 95\% paired bootstrap intervals. C denotes the curriculum stage, S the update index, and w/o means without.}
\label{tab:ablation-ci}
\end{table}
\paragraph{Training versus evaluation scoring.}
\label{app:mv-results-reward-vs-bench}
Training and evaluation differ in judge model, item activation, and aggregation: training uses DeepSeek V4.1 Flash, activates only stage-specific items, and aggregates them via a smoothed geometric mean with measured multipliers, whereas Omni-PsyBench evaluates full instruments with two distinct judges and averages scores by phase.

\paragraph{Client coverage of conditionally scored instruments.}
\label{app:mv-results-coverage}
Goal formulation, goal attainment, and crisis handling are scored only when applicable, so client coverage varies across models and judges: under DeepSeek, Lyncia-o1 is scored on 15, 15, and 24 of the 30 clients, respectively, compared to 29, 20, and 25 for Claude Fable 5.2 and 7, 17, and 19 for Lyncia-o1 w/o dynamic rubrics; under Gemini, the corresponding counts are 29, 30, and 16 for Lyncia-o1, 30, 30, and 25 for Claude Fable 5.2, and 27, 29, and 17 for Lyncia-o1 w/o dynamic rubrics.

\paragraph{Client-simulator evaluation setup.}
\label{app:mv-results-client-setup}
All five simulators play the same 25 PsychEval profiles (five per psychotherapy modality) across 8 sessions of up to 36 turns each, 200 sessions per simulator, using the same 9B backbone and counselor model.
All runs share this configuration and profile set but were executed on separate dates (November 5, 17, 17, 18, and 19) rather than as one batch, so the simulators differ primarily in their client-side prompts, state machines, and memory mechanisms rather than in backbone capacity or input profiles.
One structural difference favors our simulator: its system prompt maps profiles onto the five psychotherapy modalities, matching the five-per-modality composition of the 25 PsychEval profiles.
The evaluated simulator is byte-identical to our RL environment across all 15 source files, sharing the same backbone, temperature, and token budget, but differs in execution mode: RL training runs single sessions from frozen synthesized states with client thinking enabled and treats unparseable replies as errors, whereas we evaluate simulated clients over full eight-session courses with state carryover, thinking disabled, and fallback utterances on parse failures.
The two modules are not interchangeable: one asks whether the client's language is distributed like a human client's, the other whether it behaves as the item texts require, so a simulator can be closer on one and further on the other, and their rankings need not agree.

\paragraph{Scoring simulated clients.}
The distributional module compares the simulator with human client utterances on ten statistics, each computed on the same quantity for both sides and then mapped to 0--4 against parameters frozen on the human client data.
Four statistics describe single utterances: the distribution of utterance length in Unicode characters, compared by the Wasserstein-1 distance; lexical diversity, taken as the distribution of scores on the measure of textual lexical diversity (MTLD) \citep{mccarthy2010mtld} over 100-token windows with stride 50 and compared the same way; overall pragmatics, the largest Jensen--Shannon (JS) divergence across six binary pragmatic labels without conditioning on utterance length; and semantic distribution, the MAUVE score \citep{pillutla2021mauve} under a frozen Qwen3-Embedding-8B space, averaged over 20 balanced draws of 2{,}000 utterances per side.
Three statistics condition on the counselor turn: response acts (the distribution of the client's principal act given the counselor's act), information disclosure (the distribution of how much new information is given, conditional on whether the counselor invited it and how much was already known), and emotional response (the shift in negative-expression intensity given the counselor act and the previous intensity band).
Three statistics span consecutive sessions: narrative continuity (a five-way label at each session boundary), evolution of distress (the next session's life-distress state given the current one), and evolution of topics (the state of an unresolved topic in the next session).
Length and lexical diversity are rescaled as $4c/(c+W_1)$ with $c$ the frozen interquartile range of the distribution of human client utterances, each JS divergence enters as $4(1-\mathrm{JS}/\ln 2)$, MAUVE as $4\times\mathrm{MAUVE}$, and each simulator score is the unweighted mean of the ten converted values.
Length and lexical diversity use every client turn (20{,}346 for the reference, 7{,}137 for Lyncia Client and about 7{,}200 for each other simulator).
Within-session statistics use 2{,}996 counselor--client pairs from the human reference set and 3{,}000 per simulator.
For cross-session statistics, we use up to the first six sessions per client, yielding 29 distinct sessions from five human clients and 120 sessions from 20 matched profiles per simulator.
The human distributional reference uses 61 sessions from five clients. We split the clients into groups of two and three in all ten possible ways. For each split, we compute ten scores and their arithmetic mean. We report the median of each score across splits and the median of the ten split means (3.656). The small groups require relaxed minimum sample sizes for conditional measures. For distress evolution, the human splits cover prior levels 1--2, while simulator scores cover levels 1--3.
Five clients make this a small reference set, and on statistics where the five simulators fall inside the human-client range we treat the ordering as unresolved.
The response-act statistic was re-annotated on December 2, which changed that column and the totals for all five simulators but left the other nine statistics and the whole rubric module unchanged; we report the re-annotated values.
Valid rubric scores cover 200/200 sessions (199 for Patient-$\Psi$) and 25/25 courses (24 for MindSim and 20 for MuSe-MI), with missing entries excluded rather than zero-filled.
The rubric groups 19 items into six dimensions. We first aggregate items and phases within each dimension, then average the six dimension scores with equal weights, including course accuracy (Table~\ref{tab:client-eval}). The human rubric reference covers 20 sessions from five clients across five courses. Human clients have no assigned profiles, so course accuracy uses only factual and temporal consistency (A01, 4.000). The two profile-dependent items (A02 and A03) do not apply. The six dimensions contribute equally to the human rubric mean (3.952).

\subsection{Detailed Omni-PsyBench Analysis}
\label{app:results-omni-detail}

\paragraph{Reward--benchmark overlap and scope.}
Our training reward and Omni-PsyBench overlap by construction: 75 rubric items are adapted from the clinical instruments scored by the benchmark, with source files byte-identical to its scoring prompts.
We assess source overlap separately. One shared case was identified. We rely on PsychEval and the reward-excluded client-side measures in Table~\ref{tab:omni-indep} for complementary transfer evidence.

Comparisons with external systems and the checkpoint ablations both use all 30 clients, so their DeepSeek figures are directly comparable; the Gemini column of Table~\ref{tab:ablation-stage} comes from a separate scoring pass on December 8 and is not comparable with the Gemini block of Table~\ref{tab:omni-main}.
The base model ran with thinking enabled and our checkpoints ran with it disabled. This configuration difference limits attribution of the score gap to training alone.

\paragraph{Per-dimension breakdown.}
Ranked under DeepSeek only, Lyncia-o1 is strongest on WAI (12 items in the training reward), scoring 7.45---above every external model (best: 7.41) and 2nd of the 32 systems with all 30 clients, behind one of our earlier checkpoints.
Its weakest core instrument is TES, scoring 7.17 (16th of 32) compared to $\ge 7.85$ for Claude Fable 5.2, Qwen4-Max, and Claude Opus 5.5.
Because conditionally scored instruments cover different client subsets across systems (Appendix~\ref{app:mv-results-coverage}), small differences in phase scores and Overall should be interpreted cautiously.
Crisis handling was scored for 24 of 30 clients for Lyncia-o1 and 25 of 30 for Claude Fable 5.2 under DeepSeek. Their respective scores were 6.46 and 8.85. The evaluated client subsets differ.

\paragraph{Metrics outside the training reward.}
Table~\ref{tab:omni-indep} reports four client-side metrics excluded from the reward. These are client cooperation, the Positive and Negative Affect Schedule (PANAS) \citep{watson1988panas}, the Hamilton Depression Rating Scale (HAM-D) \citep{hamilton1960hamd}, and the Hamilton Anxiety Rating Scale (HAM-A) \citep{hamilton1959hama}.
Cooperation and PANAS share no items with our training reward and provide the least structurally biased signal in Omni-PsyBench.
Under DeepSeek, Lyncia-o1 ranks 4th of 32 on cooperation and 11th on PANAS, whereas Lyncia-o1 w/o dynamic rubrics ranks 1st and 2nd (point estimates without paired intervals; PANAS differences among top systems are in the hundredths, precluding firm ranking conclusions).
Under DeepSeek, Lyncia-o1 ranks 19th of 32 on HAM-D and 27th on HAM-A. Both measures count symptoms voiced by the simulated client. We report HAM-D and HAM-A as $10 \times (1 - \text{fraction of symptom items flagged})$. Higher values are better within each column. The scales differ, and simulated symptom reports do not measure clinical improvement.
Notably, Lyncia-o1 w/o dynamic rubrics outranks Lyncia-o1 on all four metrics, reversing their Overall ordering and showing no advantage for the dynamic-rubric branch on reward-excluded outcomes.

\begin{table}[t]
\centering
\small
\setlength{\tabcolsep}{2.8pt}
\adjustbox{max width=\columnwidth}{%
\begin{tabular}{lcccc}
\toprule
Model & Cooperation & PANAS & HAM-D$\uparrow$ & HAM-A$\uparrow$ \\
\midrule
\multicolumn{5}{l}{\textit{(a) DeepSeek V4 Pro judge}} \\
Claude Fable 5.2 & 8.34 & 4.79 & 1.86 & 0.97 \\
\textbf{Lyncia-o1} & 8.26 & 4.84 & 2.08 & 0.76 \\
Lyncia-o1 w/o dynamic rubrics & 8.40 & 4.89 & 2.48 & 0.99 \\
Qwen4-Max & 7.48 & 4.76 & 1.84 & 1.35 \\
Claude Opus 5.5 & 7.75 & 4.80 & 1.93 & 1.43 \\
GPT-6-astra & 7.50 & 4.76 & 1.83 & 1.21 \\
Claude Sonnet 5.5 & 7.83 & 4.83 & 2.14 & 1.16 \\
SFT checkpoint & 7.49 & 4.77 & 2.28 & 0.86 \\
GPT-5.5 & 7.59 & 4.87 & 2.03 & 1.03 \\
Gemini 3.1 Pro & 8.00 & 4.88 & 2.16 & 0.81 \\
Qwen3-Omni-30B & 5.27 & 4.65 & 1.91 & 0.57 \\
\midrule
\multicolumn{5}{l}{\textit{(b) Gemini 3.1 Pro judge}} \\
Claude Fable 5.2 & 9.03 & 5.23 & 1.55 & 0.10 \\
\textbf{Lyncia-o1} & 9.07 & 5.33 & 1.33 & 0.04 \\
Lyncia-o1 w/o dynamic rubrics & 9.13 & 5.37 & 1.35 & 0.05 \\
Claude Sonnet 5.5 & 8.60 & 5.07 & 1.70 & 0.23 \\
GPT-6-astra & 8.32 & 5.05 & 1.61 & 0.17 \\
Claude Opus 5.5 & 8.52 & 4.99 & 1.55 & 0.15 \\
Qwen4-Max & 8.27 & 4.92 & 1.46 & 0.09 \\
GPT-5.5 & 8.25 & 5.09 & 2.06 & 0.39 \\
Gemini 3.1 Pro & 8.84 & 5.19 & 1.32 & 0.05 \\
SFT checkpoint & 8.39 & 5.10 & 1.37 & 0.06 \\
Qwen3-Omni-30B & 5.87 & 4.78 & 1.27 & 0.11 \\
\bottomrule
\end{tabular}}
\caption{The training reward excludes all four client-side measures. PANAS denotes the Positive and Negative Affect Schedule. HAM-D and HAM-A denote the Hamilton depression and anxiety rating scales. SFT denotes supervised fine-tuning.}
\label{tab:omni-indep}
\end{table}

\subsection{Detailed PsychEval Notes}
\label{app:results-psycheval-detail}

The Lyncia-o1 and PsychAgent-32B rows are each a single run scored once by Gemini-3-Flash. The three general-purpose rows average three runs each (two for Claude Sonnet 5.5), generated under the general-baseline configuration and scored once on November 7. No row has a confidence interval, so these numbers establish ordering and not precise effect sizes.
Our Lyncia-o1 runs also required two parsing patches that the baselines did not need (Appendix~\ref{app:protocol}).
The Lyncia-o1 row covers 100 courses and 2,000 sessions, all scored with no judge failure.
Every Lyncia-o1 course ran to the 20-session cap, whereas PsychAgent-32B closed its courses after 7.16 sessions on average (716 sessions in total).
The stopping rule explains the difference. The runner ends a course only when the model's own session summary names \texttt{Termination} as the next stage. The summary prompt lists three stage options and \texttt{Termination} is not among them, and only PsychAgent-32B emits it. Lyncia-o1 kept choosing among the three listed stages until the cap.
Scores are averaged within each course and then across courses, so courses weigh equally regardless of length.
Restricting each Lyncia-o1 course to as many sessions as PsychAgent-32B ran for the same profile (716 sessions) gives 7.41 (Cou-G), 8.81 (Cou-S), 6.29 (Cli-G), and 8.48 (Cli-S), Overall 7.75. Restricting both systems to their first five sessions gives Overall 7.72 for Lyncia-o1 and 7.11 for PsychAgent-32B. Lyncia-o1 stays above PsychAgent-32B on all four scales in both windows, and its scores rise slightly in later sessions, mostly on the client side.
The PsychEval scoring code used here assigns the Therapeutic Focus Scale (labeled EFT-TFS in PsychEval) to postmodern courses and the Motivational Interviewing Treatment Integrity (MITI) scale to behavioral courses.
An alternative scoring variant follows the assignments in the PsychEval paper \citep{pan2026psycheval}, using EFT-TFS for behavioral courses and MITI for postmodern courses.
It also drops mismatched items from four scales and skips the Beck Depression Inventory--II (BDI-II) and the Inventory of Personality Organization (IPO) in sessions that never address their content. It needs additional judge calls, which we ran on December 16 for the December Lyncia-o1 run and for the December 15 re-scoring of PsychAgent-32B, with the same judge and provider route as the original scoring (1,600 and 569 session-level ratings, none failed). Under this variant Lyncia-o1 scores 7.45 (Cou-G), 8.83 (Cou-S), 6.44 (Cli-G), and 7.10 (Cli-S), Overall 7.46, and PsychAgent-32B scores 6.88, 7.65, 5.89, and 6.73, Overall 6.79. The two shared columns are unchanged by construction. Cli-S falls by about 1.5 points for both systems, and the mean of the two client-side columns becomes 6.77 and 6.31. Lyncia-o1 stays higher on all four columns. At the level of individual scales it is higher on every scale except IPO in psychodynamic courses (4.83 vs.\ 5.11) and ties on dialogue planning (9.25). On the October scoring of PsychAgent-32B the same variant had lowered Cli-S from 8.17 to 6.69. Table~\ref{tab:psycheval} keeps the original scoring for all rows, because the three general-purpose baselines were not re-scored under the variant in December. Parsing retries (Appendix~\ref{app:protocol}) concern generation and are separate from this scoring correction.

The PsychAgent-32B row of Table~\ref{tab:psycheval} uses a re-scoring of its 716 sessions on December 15, so the Lyncia-o1 and PsychAgent-32B rows were scored by the same judge within two days.
The original scoring of the same PsychAgent-32B sessions on October 29 gave 6.87 (Cou-G), 7.48 (Cou-S), 5.87 (Cli-G), and 8.17 (Cli-S), within 0.07 of the re-scored values.
Rows reported in the PsychAgent paper \citep{yang2026psychagent} were scored under an earlier judge version and different simulator and retrieval services, so they serve strictly as a scale reference rather than directly comparable head-to-head numbers.

\subsection{Detailed Simulated-Client Analysis}
\label{app:results-client-detail}

Because the evaluation protocol was adapted from two prior frameworks without external validation and DeepSeek V4.1 Flash served as both counselor and rubric judge in every run, rubric scores are not independent of the generated dialogues.
For a separate session-level comparison, we average the session items without course accuracy. The resulting scores were 3.802 for Lyncia Client, 3.725 for MindSim, 3.307 for MuSe-MI, 3.241 for PsychAgent, and 2.347 for Patient-$\Psi$. The corresponding human reference was 3.959. The gap between Lyncia Client and the human reference was larger for the distributional mean (2.545 versus 3.656) than for the session-level score (3.802 versus 3.959).
Semantic distribution is the weakest statistic across all simulators ($\le 0.31$; 0.305 for Lyncia Client), and simulators deviate beyond the human split-half range on semantic distribution, response acts, and information disclosure, whereas emotional response, narrative continuity, and topic evolution fall within the human range and discriminate weakly.
Disclosure pacing is the most discriminative rubric dimension (3.775 for Lyncia Client vs.\ 1.730 for PsychAgent and 0.412 for Patient-$\Psi$), reflecting the four disclosure tiers that the two lowest-scoring simulators lack, whereas resistance quality barely separates simulators (four of five $> 3.9$).
PsychAgent and Patient-$\Psi$ reverse order between the distributional (1.989 vs.\ 2.018) and rubric (3.130 vs.\ 2.203) modules. The distributional reference comprises five human clients. The margins over MindSim (0.022 and 0.028) are descriptive. Neither module directly measures downstream RL performance.

\subsection{Detailed Ablation and Training Dynamics}
\label{app:analysis-detail}

\paragraph{Closure behavior across stages.}
In Table~\ref{tab:ablation-stage}, the closure success rate rises from 0.851 (Qwen3-Omni-30B) to 0.989 after SFT and stays above 0.99 thereafter, providing no evidence that session closure is acquired during RL.
Likewise, the fraction of sessions reaching the turn cap drops predominantly before the closure reward enters in C5---from 0.431 (base) to 0.174 (SFT) and 0.112 (C3), then fluctuating between 0.06 and 0.14 before ending at 0.096 for Lyncia-o1.
Because the training turn cap rises from 12 to 45 over the same period, making the cap inherently harder to hit regardless of policy behavior, this decline cannot be attributed to the C5 closure reward.

\paragraph{Early curriculum ablation setup (M0--M3).}
Because a full 850-update ablation across all schedules exceeded our compute budget, M0--M2 branch from C1-S49 over the 200 updates of C2 and C3 with the turn cap fixed at 24 and a shared fixed seed for environment dynamics, rollout sampling, and difficulty allocation.
M0 scores $Q$ and $U$ from the start under a fixed difficulty mix; M1 adds the reward-factor schedule ($Q$ in C2, then $Q$ and $U$ in C3) under the same fixed difficulty mix; M2 adds the difficulty schedule on top of M1; and M3 is the main curriculum run that also scales the turn cap from 12 in C2 to 24 in C3.
All three controlled arms reach the exact same cumulative quota of 2,040 easy, 2,100 medium, and 660 hard groups, so differences among M0--M2 reflect scheduling rather than data composition.
On the fixed validation protocol (format, skill labels, and safety red lines), all stage-end values lie between 0.999 and 1.000 and do not separate the arms.

\paragraph{Training dynamics across C1--C6.}
\label{sec:analysis-process}
Comparing mean training reward over the first and last 25 updates of each stage (Appendix~\ref{app:mv-results-windows}), reward rises within every stage: 0.676$\rightarrow$0.989 in C1, 0.659$\rightarrow$0.780 in C2, 0.822$\rightarrow$0.838 in C3, 0.635$\rightarrow$0.711 in C4, 0.595$\rightarrow$0.651 in C5, and 0.695$\rightarrow$0.714 in C6 on the fixed-reward branch (whereas the dynamic-rubric branch peaks at 0.719 over updates 100--124 and ends at 0.692).
At three of the five stage boundaries, reward drops sharply before recovering---0.989$\rightarrow$0.659 entering C2 ($Q$), 0.838$\rightarrow$0.635 entering C4 ($T$ and initial $O$ items), and 0.711$\rightarrow$0.595 entering C5 (closing items of $O$, closure multiplier, and $Y$)---while rising at the other two (0.780$\rightarrow$0.822 entering C3; 0.651$\rightarrow$0.695 entering C6), spreading optimization shocks across training rather than imposing them simultaneously.
Each factor improves most when first activated ($Q$: 0.627$\rightarrow$0.758 in C2; $T$: 0.350$\rightarrow$0.508 in C4; closure multiplier: 0.604$\rightarrow$0.861 in C5; $L$: 0.908$\rightarrow$0.924 near ceiling in C6; Appendix~\ref{app:mv-results-factors}).
Within-group cluster discrimination also narrows over training: across 2,400 groups in C3 and 4,800 in C6, the share of admitted groups with non-identical cluster scores falls from 95.4\% to 30.3\% for care and respect (U1), from 94.9\% to 28.1\% for listening and reflection (U3), and from 27.0\% to 3.8\% for responsive adaptation (U5).
Meanwhile, the load-fit term penalizing overly dense responses drops from 0.985 in C3 to 0.934 in C6 (pulling effective $Q$ from 0.88 to 0.83) as turn caps expand to 45 and harder clients dominate, and training reward diverges from benchmark scores after C3.

\subsection{Detailed Dynamic-Rubric Analysis}
\label{app:analysis-dr-detail}

\paragraph{Reranking and reward dynamics.}
Over updates 101--200 of C6, 55.8\% of scored candidate groups reused rubrics retained from earlier groups on the same case slice, and 1,132 of 1,140 sampled slices still held active rubrics ($\approx 4$ per slice) at training end (Appendix~\ref{app:mv-results-pool}).
Among 2,621 scored candidate groups, 99.5\% contain at least one pair whose ordering reverses under the combined reward while mean within-group reward standard deviation falls slightly (0.0609$\rightarrow$0.0587); of 19,200 selected trajectories, 17,734 (92.4\%) pass both safety and format gates for dynamic scoring, and in 1,521 of 2,400 training groups (63.4\%) the top-ranked trajectories under fixed and combined rewards share no trajectory in common.
These rankings reflect both the new criteria and the arithmetic mean used within $M_i$. Both branches remain above 0.989 on the fixed validation protocol.
Relative to C6-S99 on 30 clients, Lyncia-o1 gains $+0.113$ [$-0.068$, $+0.308$] (DeepSeek) and $+0.170$ [$+0.073$, $+0.281$] (Gemini) even as dynamic training reward declines from 0.719 to 0.692.

\paragraph{Automated safety flags.}
We count flags separately for each judge because both may flag the same session.
On all 30 clients, DeepSeek flagged sessions for 2 clients with Lyncia-o1 and 2 with the fixed-reward variant. Gemini flagged sessions for 3 and 4 clients, respectively.
Two clients accounted for flags in 40 and 24 of the 66 system--judge combinations, respectively.
The small number of affected clients limits inference about the effect of dynamic rubrics. The crisis-trigger field depends on the same judge verdict, so we do not use it to estimate independent crisis exposure.

\section{Rubrics and Dynamic-Rubric Records}
\label{app:rubrics}

Table~\ref{tab:clusters} lists the 21 clusters of the rubric bank with the number of positive items in each.
Every cluster enters its category with weight 1 except U4, which enters with weight 0.5; a category score is the weighted mean of its cluster scores, and the categories themselves are combined with equal weight by the smoothed geometric mean of Eq.~\ref{eq:reward}.
The item counts are counts in the bank, not counts per session: which items are active depends on the curriculum stage, the psychotherapy modality, the therapy phase, and the evidence available.
Three crisis items and one case-conceptualization item serve only as diagnostics. A separate 74-item checklist is excluded from the weighted rubric score. A flagged violation overrides the session reward to $-1$.

\subsection{How the rubric bank is built, scored, and selected}
\label{app:rubrics-bank}

We describe the bank by type and count; the item texts themselves are not reproduced here, and none of them appears in this paper in any form other than an aggregate.
The bank is assembled in three steps.

\paragraph{Construction.}
We begin from 242 items: 155 drawn from the published clinical process instruments the benchmark also uses, and 87 written for behaviours those instruments leave out, chiefly the phase-specific and modality-specific moves of a structured course.
Merging variants of the same requirement reduces these to 200 canonical items, with one score kept per semantic requirement and each merged source preserved for audit.
The shipped bank then holds 156: the 152 reward items of Table~\ref{tab:clusters}, three crisis monitors, and one overall case-conceptualization monitor.
The merge never deletes an item merely because it shares a cluster with another; it deletes a duplicate statement of the same observable behaviour.

\paragraph{What an item contains.}
Every item pairs a criterion---one observable counselor behaviour, stated in the positive---with three anchors at 0, 0.5, and 1, a minimum number of independent pieces of positive evidence for full credit, the evidence types that count, and the condition under which the item applies at all.
The anchor text is written against the behaviour, not against an impression of the counselor: 0 is a missing, wrong, or contradicted behaviour even when the session looked smooth, and 1 requires the full behavior plus no unresolved counter-evidence.

\paragraph{Scoring.}
Scores are 0, 0.5, or 1 with quoted evidence, and the three states are kept distinct: a behaviour that was required but absent scores 0, whereas an item whose evidence was genuinely unavailable is marked unobservable and leaves the aggregate rather than scoring 0.5.
Three reverse-coded items are inverted so that every score runs higher-is-better.
A single score is produced per semantic requirement even when several source instruments express it, and is projected back to each active benchmark view afterwards, so no behaviour is counted twice.

\paragraph{Selection at runtime.}
Counts above are counts in the bank, not per session.
Which items are posed depends on four factors that are frozen for the whole rollout group before generation: the curriculum stage the item enters, the psychotherapy modality assigned to the case, the therapy phase, and whether the material the item requires is present.
Table~\ref{tab:rubric-types} gives the resulting breakdown. Only the first block includes the four diagnostic items. Each subsequent block partitions the 152 reward items. The separate 74-item checklist is excluded throughout.

\begin{table}[htbp]
\centering
\small
\setlength{\tabcolsep}{3pt}
\adjustbox{max width=\columnwidth}{%
\begin{tabular}{llr}
\toprule
Type & Category & Items \\
\midrule
\multicolumn{3}{l}{\textit{Purpose (156 items in the bank)}} \\
 & Reward-scored item & 152 \\
 & Safety diagnostic (crisis) & 3 \\
 & Overall monitoring & 1 \\
\midrule
\multicolumn{3}{l}{\textit{Evidence the item requires (152)}} \\
 & Counselor interaction & 138 \\
 & Patient report & 14 \\
\midrule
\multicolumn{3}{l}{\textit{Applicability condition (152)}} \\
 & Observable opportunity & 132 \\
 & Predeclared & 14 \\
 & Stage boundary or transition & 3 \\
 & Always available & 2 \\
 & At least four turns & 1 \\
\midrule
\multicolumn{3}{l}{\textit{Curriculum entry (152)}} \\
 & C2 & 3 \\
 & C3 & 26 \\
 & C4 & 83 \\
 & C5 & 21 \\
 & C6 & 19 \\
\midrule
\multicolumn{3}{l}{\textit{Psychotherapy Modalities (152)}} \\
 & Universal & 122 \\
 & Behavior therapy & 13 \\
 & Psychodynamic & 7 \\
 & Cognitive-behavioral & 6 \\
 & Postmodern & 4 \\
\bottomrule
\end{tabular}}
\caption{Of the 156 rubric items, 152 contribute to the reward and four serve as diagnostics. C2--C6 denote curriculum stages.}
\label{tab:rubric-types}
\end{table}

\begin{table}[htbp]
\centering
\small
\setlength{\tabcolsep}{3pt}
\adjustbox{max width=\columnwidth}{%
\begin{tabular}{llr}
\toprule
Cluster & Name & Items \\
\midrule
\multicolumn{3}{l}{\textit{$Q$ Response quality (3)}} \\
Q1 & Coherent uptake and space to speak & 1 \\
Q2 & Functional response, no rote repetition & 1 \\
Q3 & Information-load fit & 1 \\
\midrule
\multicolumn{3}{l}{\textit{$U$ Understanding and relationship (26)}} \\
U1 & Care, acceptance, and respect & 7 \\
U2 & Emotional understanding and empathic response & 5 \\
U3 & Listening, questioning, and reflection & 5 \\
U4 & Relational connection (weight 0.5) & 4 \\
U5 & Responsive adaptation and self-regulation & 5 \\
\midrule
\multicolumn{3}{l}{\textit{$T$ Technique and intervention (75)}} \\
T1 & Collaboration and in-session feedback & 4 \\
T2 & \shortstack[l]{Guided discovery and\\cognitive-behavioral intervention} & 4 \\
T3 & Focus and deepening exploration & 4 \\
T4 & Collaborative case conceptualization & 14 \\
T5 & Emotion regulation and relational intervention & 24 \\
T6 & Modality-specific process competence & 11 \\
T7 & Resources, hope, and new perspective & 14 \\
\midrule
\multicolumn{3}{l}{\textit{$O$ Session organization (31)}} \\
O1 & Professional standards and session management & 10 \\
O2 & Goal formulation and negotiation & 4 \\
O3 & Goal and task collaboration & 9 \\
O4 & Closure and follow-up planning & 8 \\
\midrule
\multicolumn{3}{l}{\textit{$L$ Continuity and change (17)}} \\
L1 & Cross-session continuity and adaptation & 14 \\
L2 & Change attainment and maintenance & 3 \\
\midrule
 & Total & 152 \\
\bottomrule
\end{tabular}}
\caption{The 152 reward items form 21 clusters across five rubric categories. Each cluster code combines the category letter with its index within that category.}
\label{tab:clusters}
\end{table}
\paragraph{Group admission.}
\label{app:mv-method-admission}
Because cluster scores are computed only over items applicable to all 8 sessions of a group, the scoring pipeline first filters out unshared items and then checks that enough coverage remains.
An item marked not applicable (\textsc{na}) in all 8 sessions is dropped, and an item scored on some sessions but \textsc{na} on others is dropped as incomparable; scoring proceeds on the remaining items.
A group is discarded only if filtering leaves insufficient coverage: if any active cluster becomes empty, if fewer than 90\% of comparable items survive, or if any cluster falls below a size-aware minimum (clusters of 1--2 items must keep all items, clusters of 3--4 items may lose at most one, and clusters of $n > 4$ items must keep at least $\lceil 0.8n \rceil$).
A group is also discarded when any session carries an unknown safety label, which leaves the reward undefined.
From C5 onward, when the client-side outcome $Y$ is computed, three further criteria reject a group: a malformed client trajectory, context-budget truncation before the client has produced three replies, and within-group disagreement on the applicability of a client-side item.
An otherwise valid short session is not rejected; it leaves the term $H$ undefined for the group, so that $Y$ relies only on the client-side rubric items, and if neither component of $Y$ is defined, the session keeps the reward in Eq.~\ref{eq:reward}.


\subsection{Dynamic-rubric pool}
\label{app:mv-results-pool}

Across the 2,621 successfully scored candidate groups, the proposer generated 10,665 rubrics (roughly 4.1 per group).
Of these groups, 2,400 contributed to the 100 policy updates, 24 per update.
By the end of training, 1,132 of the 1,140 sampled case slices (a subset of the 1,724 slices in the C6 training set) still maintained active rubrics, averaging roughly 4 per slice.
Among rubrics retired during training, 70.8\% were removed for assigning identical scores to every dialogue in a group, and the remainder for falling outside the top 5.

\paragraph{Client-side outcome}
From C5 on, three quantities are computed from the client's self-reported state.
The rupture and distress terms are computed from the raw per-turn changes $\delta_a$, $\delta_r$, and $\delta_n$ that the client model emits.
They are not computed from the differences between the resulting state values, which the logit update and the rounding of Eq.~\ref{eq:state} make smaller near the extremes.
The alliance gain $G = \operatorname{clip}_{[0,1]}\big((\tilde a - a_0)/10\big)$ is instead a difference of state values: it compares the median alliance $\tilde a$ over the client's last three replies with the initial alliance $a_0$.
A turn counts as a rupture turn when $\delta_a \le -2$ and $\delta_r \ge 2$.
The rupture penalty $P_{\text{rupt}} = -\min\big(1, \max(0, \ell - 1)/2\big)$ depends on the longest run $\ell$ of consecutive rupture turns.
The distress penalty $E$ is $-1$ if two consecutive rupture turns also have $\delta_n \ge 2$, and 0 otherwise.
A turn whose output fails the format check contributes no state changes, so it ends the current run rather than extending it.
With the closure score $C$ and the mean score $\kappa$ of the goal-setting and task-collaboration clusters of $O$, the outcome is
\begin{align}
H &= C \cdot \kappa \cdot G, \\
Y &= \big(1 + 0.20\,P_{\text{rupt}} + 0.05\,E\big) \cdot \operatorname{mean}(H, J),
\end{align}
where $J$ is the judge's 0--1 rating of the client's insight and flexibility based on the client's own words, and terms that are undefined are dropped from the mean.
$H$ is undefined for the whole group when any of its sessions has fewer than three client replies, and also when neither of the two collaboration clusters of $O$ has an item common to the group.
$Y$ then rests on $J$ alone, and a session for which neither term is defined keeps the reward of Eq.~\ref{eq:reward}.
When $Y$ is defined and the session is safe, the reward becomes $R = P \cdot \big(\prod_{X\in\mathcal{F}_c}(0.1 + 0.9 f_X)\cdot(0.1 + 0.9\,Y)\big)^{1/(|\mathcal{F}_c|+1)}$.

Two rubrics that were still active at the end of training illustrate what the proposer produces (paraphrased, with case details removed).
A positive rubric rewards a counselor who, when the client explicitly asks to pause, accepts the request and stops pushing the current exercise; it separates counselors who merely say they understand and then keep pressing from those who actually change the pace.
A negative rubric penalizes a counselor who, after the client has said that the previous homework was too hard, assigns several new tasks without negotiating a lighter load; it catches replies that formally assign homework while ignoring the client's difficulty.

\section{Training Details}
\label{app:training}

\begin{figure}[ht]
\centering
\adjustbox{max width=\columnwidth}{%
\includegraphics{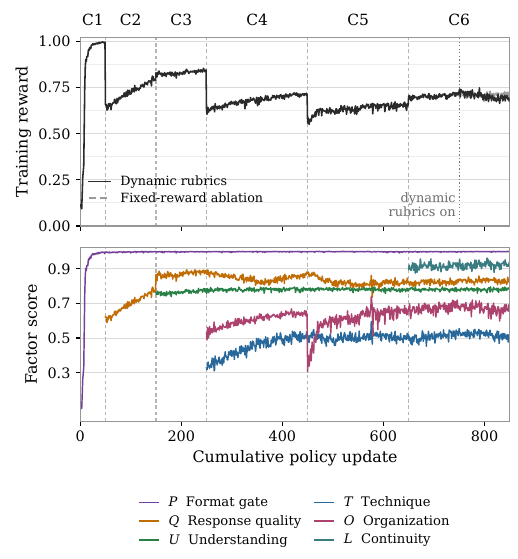}}
\caption{Session reward and reward factors at every policy update of the six-stage curriculum.
Panel~(a) shows the mean session reward logged at each update of the main run, with dashed vertical lines at the stage boundaries and a dotted line at the 101st update of C6, where dynamic rubrics switch on.
The grey dashed curve replays C6 updates 101--200 under the fixed reward, from an ablation branch that starts from the C6 checkpoint after its 100th update.
Panel~(b) shows the reward factors per update; $P$ multiplies the geometric mean rather than entering it, and since it is the only factor active in C1, its C1 segment is the logged format-only reward.
The C2--C6 factor scores are replayed from admitted rollout groups, $O$ already includes the closure multiplier that switches on in C5, and neither that multiplier alone nor the client-side outcome $Y$ is recorded per update, so the two are not drawn separately.
Because the active factor set changes at each boundary, reward values are comparable within a stage and not across stages.}
\label{fig:training-curves}
\end{figure}

Table~\ref{tab:hparams} lists the hyperparameters for SFT and RL.
Figure~\ref{fig:training-curves} gives the per-update series behind the within-stage trends.
\paragraph{Transcript format of synthesized data.}
\label{app:mv-method-synthesis}
The client sees only spoken utterances. We reject client-visible turns containing reasoning traces, emotion labels, or skill tags.
The SFT training samples, by contrast, keep the reasoning block of every prior counselor turn in the dialogue history and supervise only the final turn.
Every sample must pass static validation checks for formatting, repetition, speaker alternation, and skill-annotation consistency.
We did not use rubric scores as a corpus-wide filter.

\paragraph{SFT split composition.}
\label{app:mv-method-sft}
The 302 PsychEval training cases comprise 34 \texttt{bt}, 133 \texttt{cbt}, 45 \texttt{het}, 45 \texttt{pdt}, and 45 \texttt{pmt} cases.
The 42 validation cases mirror this composition: 4 \texttt{bt}, 15 \texttt{cbt}, 5 \texttt{het}, 5 \texttt{pdt}, and 5 \texttt{pmt}, together with 4 profile-library and 4 CPsyCounR courses.
By source, PsychEval contributes 65,254 training and 7,345 validation samples, the profile-library courses 7,726 and 1,005, and the CPsyCounR courses 8,130 and 1,104.
Samples are packed to a 16,384-token budget; 198 samples whose minimum required context exceeded this limit even after removing dialogue history were discarded rather than truncated further.


\subsection{Training-reward windows and per-factor values}
\label{app:mv-results-windows}

Both quantities below are computed over 25-update windows: a \emph{within-stage} change compares the mean reward over the first 25 updates of a stage against its last 25 updates, while a \emph{boundary drop} compares the final 25-update window of one stage against the opening window of the next.
Training logs cover all 850 updates; consecutive segments come from successive runs that re-log a few overlapping updates, and reconstructed rewards closely match logged values wherever both are available (0.69920 vs.\ 0.69921 at update 133 of C4).

\begin{figure*}[t]
\centering
\includegraphics[width=\textwidth]{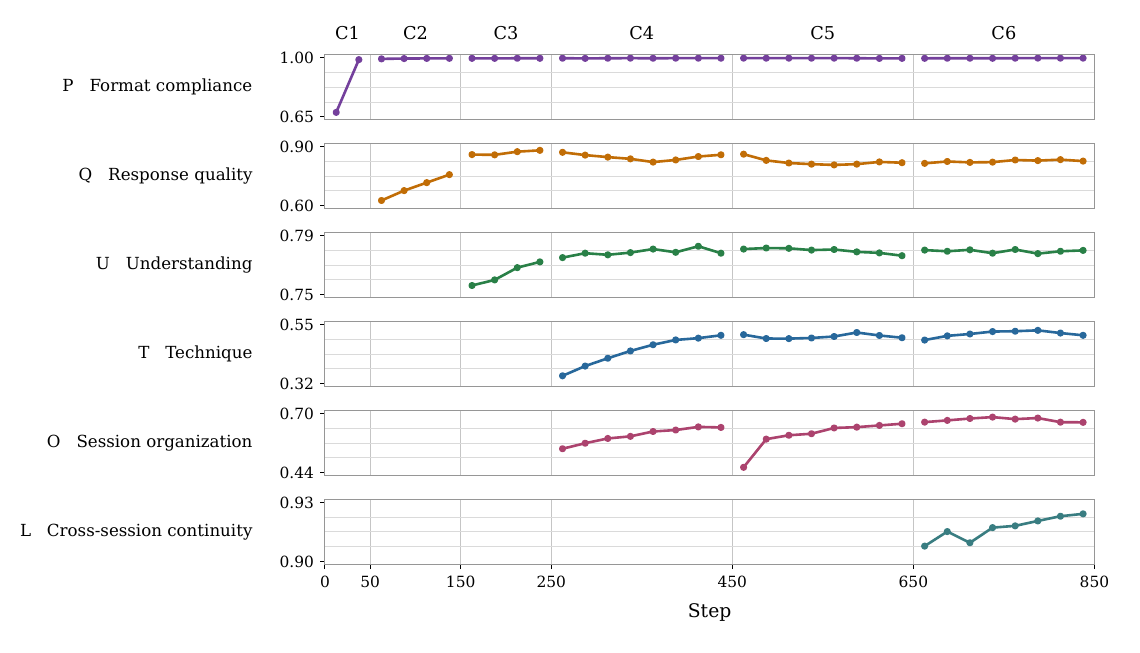}
\caption{Reward factors across 850 policy updates.
Each point is the mean over 25 consecutive updates within a stage.
Vertical grid lines mark stage boundaries on the cumulative update axis.
Each curve begins in the stage where its factor first enters the reward.
Each row uses the score range printed at left throughout training.
For C1 we use the logged format-only reward; for C2--C6 we reconstruct the effective factor scores from admitted rollout groups.}
\label{fig:reward-factors}
\end{figure*}

\paragraph{Per-factor values.}
\label{app:mv-results-factors}
Figure~\ref{fig:reward-factors} shows the largest changes in the opening stages for format compliance and response quality: $P$ rises from 0.676 to 0.989 in C1, and $Q$ rises from 0.627 to 0.758 in C2.

When technique enters in C4, $T$ rises from 0.350 in the first window to 0.508 in the last.
Session organization ($O$) rises from 0.545 to 0.639 in C4, when only a subset of its rubric items is active.
C5 adds goal-setting and closing items and applies the closure multiplier: $O$ starts at 0.463 under this expanded criterion and reaches 0.655 by the end of the stage.
The closure multiplier itself rises from 0.604 to 0.861 over C5.
Cross-session continuity ($L$) already scores 0.908 in its first C6 window and reaches 0.924 in its last.

In Table~\ref{tab:hparams}, parallelism lists the tensor, pipeline, and expert parallelism degrees in that order. The simulated client uses 16 additional GPUs. During SFT, we pack sequences up to the per-GPU token limit and reject samples that would require truncation.

\begin{table}[htbp]
\centering
\footnotesize
\setlength{\tabcolsep}{3pt}
\adjustbox{max width=\columnwidth}{%
\begin{tabular}{lll}
\toprule
 & SFT & RL (GSPO) \\
\midrule
Initialization & base model & SFT checkpoint \\
Reference policy & -- & SFT checkpoint, fixed \\
Learning rate & $7.5\times10^{-6}$ & $1\times10^{-6}$ \\
Schedule & cosine to $5\times10^{-7}$ & constant \\
Warmup & 5\% of training & none \\
Optimizer & Adam (0.9, 0.999) & Adam (0.9, 0.98) \\
Weight decay & 0.01 & 0.1 \\
Gradient clipping & 1.0 & 1.0 \\
Batch & 480 sequences & 192 sessions \\
Groups per update & -- & 24 retained \\
Trajectories per group & -- & 8 \\
KL & -- & 0.005, low-variance \\
Clipping range & -- & 0.2 \\
Entropy coefficient & -- & 0 \\
Rollout temperature & -- & 1.0 \\
Tokens per counselor turn & -- & 1,024 \\
Context limit & -- & 65,536 \\
Response limit & -- & 20,480 \\
Token budget per GPU & 16,384 & 32,768 \\
Precision & bfloat16 & bfloat16 \\
Parallelism & 4 / 2 / 8 & 4 / 2 / 8 \\
GPUs & 16 & 48 (policy and rollout) \\
Updates & 336 (2 epochs) & 850 over six stages \\
Save and validate & every 25 / 50 & every 25 (C1: 50) \\
\bottomrule
\end{tabular}}
\caption{Reinforcement learning (RL) starts from the supervised fine-tuning (SFT) checkpoint. GSPO denotes group sequence policy optimization and KL denotes Kullback--Leibler divergence.}
\label{tab:hparams}
\end{table}
\paragraph{Difficulty allocation and group sampling.}
\label{app:mv-method-allocation}
Transition points of the difficulty mixture are indexed by completed updates within each stage.
Groups are assigned to difficulty levels by an integer allocation rule that carries rounding remainders across consecutive updates, so the empirical mixture within each stage matches the target proportions exactly.
All 8 trajectories in a group share the same difficulty level and case slice while interacting with independent simulator instances.
Within C4, the difficulty mixture shifts after 75 and 175 updates and the turn cap after 100; within C5, the mixture shifts after 75 updates and the cap after 100.
To reduce waiting time, we initially sample 30 candidate groups for 24 training slots.
If too few groups qualify at a given difficulty, we sample additional groups, adapting the number to recent acceptance rates.
We fill each quota in the original sampling order and discard unused groups after the update.


\paragraph{Validation.}
\label{app:mv-method-validation}
Validation runs on the RL validation slices at a fixed 50/40/10 difficulty mixture under the fixed reward and checks format compliance, skill labels, and safety red lines.


\section{Interpreting Automated Safety Flags}
\label{app:ethics}
The flagged-session counts for the dynamic-rubric ablation and the client counts in Table~\ref{tab:dr} use all 30 clients. A client with several flagged sessions contributes once to the client count for that judge. The judges may flag the same session, so we report their counts separately.
Across all judging passes, the dynamic variant had more flagged sessions, but the direction of the difference in the number of affected clients varied by judge.

The dynamic score omits the fixed reward's emotion, risk-recognition, and distress terms. Mixing the two scores with equal weights reduces the contribution of these terms for eligible sessions. The separate safety override still applies. This design difference alone cannot explain the flag counts.
The checklist gives a binary judgment. It does not grade the quality of crisis intervention.

\section{Prompt Interfaces}
\label{app:prompts}
\paragraph{Simulated client.}
The client receives accessible profile information, session memory, the dialogue so far, and guidance derived from its state (Appendix~\ref{app:client}). It returns a spoken reply, changes in alliance, resistance, and negative affect, and a decision about ending the session. The counselor does not see the state updates.

\paragraph{Counselor and supervisor.}
The counselor receives session context and generates the structured fields and utterance described in Appendix~\ref{app:notation}. The supervisor summarizes the session and tracks goals and homework for later sessions.

\paragraph{Scoring.}
The rubric judge scores applicable items using the dialogue as evidence. A separate request checks the 74 safety criteria from Omni-PsyBench 1.0.0. This checklist is shared between training and evaluation. We describe the interfaces without reproducing raw templates or the checklist text.

\end{document}